\pdfoutput=1
\documentclass[11pt]{article}

\usepackage[letterpaper,margin=1in]{geometry}
\usepackage[T1]{fontenc}
\usepackage{lmodern}
\usepackage{microtype}
\usepackage{graphicx}
\usepackage{booktabs}
\usepackage{array}
\usepackage{caption}
\usepackage{amsmath}
\usepackage{amssymb}
\usepackage{mathtools}
\usepackage{amsthm}
\usepackage{xcolor}
\usepackage{tikz}
\usetikzlibrary{arrows.meta,calc}
\usepackage[numbers,sort&compress]{natbib}
\usepackage[hyperfootnotes=false]{hyperref}

\hypersetup{
  hidelinks,
  pdftitle={Sharp Resolution Limits for Recovering Metric Graph Topology from Diffusion Scores},
  pdfauthor={Ziqi Zhao, Yu Chen, Chuanzheng Shi, Qingjian Ni},
  pdfsubject={Preprint}
}

\definecolor{tikzink}{HTML}{202932}
\definecolor{tikznavy}{HTML}{005587}
\definecolor{tikzemerald}{HTML}{00876C}
\definecolor{tikzvermilion}{HTML}{C94A1A}
\definecolor{tikzslate}{HTML}{52606D}
\definecolor{tikzsteel}{HTML}{B8C4D0}
\definecolor{tikzframe}{HTML}{CBD5E1}
\definecolor{tikzbg}{HTML}{FAFBFD}

\theoremstyle{plain}
\newtheorem{theorem}{Theorem}
\newtheorem{proposition}{Proposition}
\newtheorem{lemma}{Lemma}

\newcommand{\R}{\mathbb{R}}
\newcommand{\E}{\mathbb{E}}
\newcommand{\dd}{\mathrm{d}}
\newcommand{\eps}{\varepsilon}
\newcommand{\KL}{\mathrm{KL}}
\newcommand{\diam}{\operatorname{diam}}
\newcommand{\Gclass}{\mathfrak{G}_D}
\newcommand{\pmval}[2]{#1\,${\pm}$\,#2}

\title{Sharp Resolution Limits for Recovering Metric Graph Topology from Diffusion Scores}
\author{%
  Ziqi Zhao\quad Yu Chen\quad Chuanzheng Shi\quad Qingjian Ni\thanks{Corresponding author: \texttt{nqj@seu.edu.cn}.}\\[0.5em]
  \normalsize School of Computer Science and Engineering, Southeast University, Nanjing, China\\[0.25em]
  \small\texttt{\{ziqizhao, chenyu02, shichuanzheng, nqj\}@seu.edu.cn}
}
\date{}

\begin{document}

\maketitle

\begin{abstract}
A diffusion score can achieve low average denoising error yet miss a short connector that holds a graph together.
How accurately must a score be learned to preserve global topology?
For regular embedded metric graphs, we characterize the critical population excess risk below which the score uniquely determines topology.
Under normalized power-law noise schedules with fixed nonnegative exponents, this threshold scales with the product of the feature's probability mass and the schedule weight near its scale, with constants independent of ambient dimension.
Both matching bounds follow from a single weighted Jensen--Shannon heat-flow identity.
Moment-matched graphs show when distinct topologies can share a single score field.
Conversely, Gaussian probes with clipped denoising residuals recover the graph even under unbounded pointwise score error.
Analytic and learned-score experiments validate this resolution law and its effect on topology recovery.
\end{abstract}

\section{Introduction}
\label{sec:intro}

Score-based diffusion models represent a data distribution through the log-density gradients of its Gaussian-smoothed laws across noise scales \citep{ho2020ddpm,song2021sde,karras2022edm}.
Near a smooth manifold or an isolated singular cone, learned scores encode tangent spaces, intrinsic dimension, pullback metrics, and local tubular or weighted-cone structure \citep{stanczuk2024dimension,sakamoto2024tubular,ventura2025geometric,diepeveen2025pullback,brosse2026boundary,zhao2026weighted}.
Many geometric networks are instead embedded metric graphs with multiple components, narrow corridors, junctions, and cycles.

\begin{figure}[t]
  \centering
  \includegraphics[width=\textwidth]{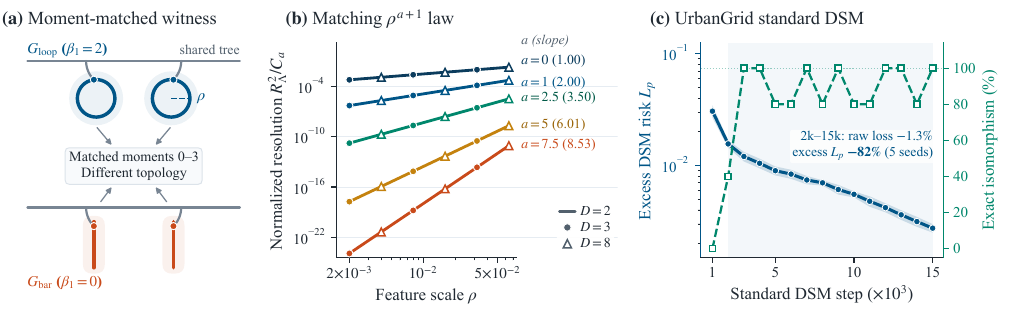}
  \caption{\textbf{Topological resolution of diffusion scores.} (a)~Replacing two small loops with vertical bars on a shared tree removes both cycles, and matching moments through third order makes the pair hard to distinguish under coarse smoothing. (b)~Normalized minimax risk follows the predicted $a + 1$ slopes across ambient dimensions. (c)~On UrbanGrid-2D, excess score risk keeps falling and exact topological recovery reaches 80--100\% after raw denoising loss levels off.}
  \label{fig:hero}
\end{figure}

On an embedded metric graph, even small average denoising error can obscure a short connector that closes a cycle or joins two components.
It can also permit a spurious bridge between separate branches.
This paper determines how small the average excess denoising risk must be to guarantee recovery of an embedded metric graph's global topology.

Topology recovery faces two obstacles beyond average score accuracy.
First, a short connector or small loop carries very little probability mass.
Coarse Gaussian smoothing blurs competing local configurations into nearly identical densities (Figure~\ref{fig:hero}a).
Under very fine noise, however, their branches separate onto nearly disjoint regions that a single score can fit locally.
Because topological signal concentrates in an intermediate noise band, fine connectivity depends strongly on how the schedule weights those scales.
Second, denoising score matching (DSM) controls only average squared error, which permits arbitrarily large local errors where pointwise tracing must be reliable.
Converting average error into uniform accuracy via smoothness incurs steep ambient-dimension penalties.

If a single score field achieves low population excess risk under two non-homeomorphic graphs, no score-only procedure can tell which graph generated the data.
Topology recovery therefore reduces to distinguishability between competing graph distributions.

We formalize this transition through the \emph{critical resolution risk}.
Strictly below this threshold, the score determines the graph's topology; above it, some non-homeomorphic pair can share a single score field.
Under a normalized power-law noise schedule, the log-uniform case weights all noise octaves equally, whereas larger exponents shift weight toward coarser scales.

\paragraph{The resolution law.}
Let $\rho$ denote the smallest feature scale and consider the normalized schedule $\dd\Lambda(\sigma) = C_a \sigma^a\,\dd\log\sigma$ with fixed exponent $a \ge 0$.
Localized regular metric-graph classes with a sufficiently fine noise floor satisfy the dimension-independent law
\begin{equation*}
  \delta_\Lambda \asymp
  \underbrace{\rho}_{\text{feature mass}}
  \times
  \underbrace{C_a \rho^a}_{\text{weight near }\rho}
  \qquad (a \ge 0).
\end{equation*}

An explicit third-order moment-matched pair achieves the matching upper bound for exponents below eight.
Higher-order moment cancellation extends this construction to every fixed nonnegative exponent.

\paragraph{One heat-flow principle for both directions.}
Both bounds come from a single weighted Jensen--Shannon heat-flow identity.
Comparing two graphs with different topologies characterizes when one score field can fit both.
Comparing the true graph with a candidate point mass turns support membership into a denoising test that recovers the graph at the matching risk threshold.

\paragraph{Contributions.}
\begin{itemize}
\setlength{\itemsep}{1pt}
\item \textbf{Resolution limits via competing graphs (Section~\ref{sec:resolution}).} We identify the optimal shared score between two competing graphs and construct connected moment-matched pairs that attain the matching minimax rate.
\item \textbf{Graph recovery via Gaussian probing (Sections~\ref{sec:energy}--\ref{sec:global}).} Clipped multi-scale denoising residuals turn average score error into a tubular cover with dimension-free constants, and annular reconstruction recovers the canonical multigraph at the matching risk scale.
\item \textbf{Empirical validation (Section~\ref{sec:exp}).} Analytic and kernel-score trials verify the scaling law and robustness to local score spikes and vanishing midlines. Neural DSM experiments show how excess risk and noise schedules govern recovery after validation loss plateaus (Figure~\ref{fig:hero}c).
\end{itemize}

\section{Problem Setup and Critical Resolution Risk}
\label{sec:setup}

We formalize topological resolution via the infimum of pairwise minimax risks over non-homeomorphic graphs.
We work in ambient dimension $D \ge 2$ and use natural logarithms throughout.
For any set $G \subset \R^D$, let $d(x, G) := \inf_{y \in G}\|x - y\|$ denote Euclidean distance to $G$, and let $G^{(r)} := \{x \in \R^D : d(x, G) \le r\}$ denote its closed $r$-tube.
Let $\phi_\sigma$ denote the centered isotropic Gaussian density with variance $\sigma^2$ per coordinate.

\paragraph{Embedded metric graphs and canonical topology.}
A compact embedded metric graph $G \subset \R^D$ is a finite union of positive-length $C^2$ arcs whose interiors are injectively embedded and pairwise disjoint.
These arcs meet only at endpoints and admit one-sided unit tangents there.
Each graph carries a full-support probability measure $\mu_G$ and intrinsic arclength distance $d_G$, set to $\infty$ across distinct components.
Parallel edges, self-edges, and multiple components are allowed.
Suppressing degree-two vertices yields the \emph{canonical multigraph} $(V, E)$, whose vertices have degree other than two and where vertex-free circles carry no vertices.
Two graphs are topologically equivalent ($G \simeq H$) when their supports are homeomorphic.
Homeomorphism preserves vertex degrees, edge incidences, parallel and self-edge multiplicities, and Betti numbers, making it strictly finer than matching Betti numbers alone.

\paragraph{Normalized scores and multi-scale excess DSM risk.}
Convolving $\mu_G$ with $\phi_\sigma$ yields the smoothed density $p_\sigma := \phi_\sigma * \mu_G$ and dimensionless normalized score $u_p(z, \sigma) := \sigma \nabla_z \log p_\sigma(z)$.
For $X = Y + \sigma Z$ with independent $Y \sim \mu_G$ and $Z \sim \mathcal{N}(0, I_D)$, Tweedie's identity \citep{efron2011tweedie} gives $u_p(z, \sigma) = \E[-Z \mid X = z]$.
Fix noise bounds $0 < s < S < \infty$, a finite positive schedule $\Lambda$ on $[s, S]$, and a measurable score oracle $\tilde u$.
The multi-scale excess squared denoising risk is
\begin{equation}
  L_{p,\Lambda}(\tilde u) := \int_s^S \E_{p_\sigma}\!\bigl[\|\tilde u(X,\sigma) - u_p(X,\sigma)\|^2\bigr]\,\dd\Lambda(\sigma),
  \label{eq:excess-risk}
\end{equation}
abbreviated $L_p(\tilde u)$ when $\Lambda$ is clear.
We focus on normalized power-law schedules $\dd\Lambda(\sigma) = C_a \sigma^a\,\dd\log\sigma$, where $C_a$ ensures $\Lambda([s, S]) = 1$ (Appendix~\ref{app:exp}).
We write $L_{\log}$ and $R_{\log}^2$ for the log-uniform case $a = 0$.
Raw DSM loss equals excess risk plus an estimator-independent Bayes floor \citep{vincent2011connection}.
Our analysis measures score error via this excess risk, and recovery algorithms access the underlying distribution only through the black-box score oracle.

\paragraph{Critical resolution risk.}
For compact metric graphs $G, H$ with smoothed laws $p_\sigma, q_\sigma$, define their pairwise minimax risk over measurable fields $v : \R^D \times [s, S] \to \R^D$ by
\begin{equation}
  R_\Lambda^2(G, H) := \inf_v \max\bigl\{L_{p,\Lambda}(v),\, L_{q,\Lambda}(v)\bigr\}.
  \label{eq:pairwise-res}
\end{equation}
Over a graph class $\mathfrak{G}$, define the \emph{critical resolution risk} as
\begin{equation}
  \delta_\Lambda(\mathfrak{G}) := \inf_{\substack{G, H \in \mathfrak{G} \\ G \not\simeq H}} R_\Lambda^2(G, H).
  \label{eq:critical-risk}
\end{equation}
Operationally, let $\eps^*_\Lambda(\mathfrak{G})$ denote the largest risk threshold $\eps \ge 0$ for which a single score-only decoder $\mathcal{D}$ uniformly recovers every graph's canonical topology whenever $L_{p_G,\Lambda}(v) < \eps$.

\begin{proposition}[Operational threshold equivalence]
\label{prop:operational}
For any graph class $\mathfrak{G}$ containing at least two non-homeomorphic elements, $\eps^*_\Lambda(\mathfrak{G}) = \delta_\Lambda(\mathfrak{G})$.
\end{proposition}
This equivalence establishes a sharp operational threshold and reduces the fundamental recovery limit to pairwise distinguishability (proof in Appendix~\ref{app:thm1}).

\begin{table}[t]
\caption{\textbf{Geometric regularity assumptions on $\Gclass(\rho; K, M)$.} Each condition excludes a specific topological degeneracy while keeping all error constants independent of ambient dimension $D$.}
\label{tab:assumptions}
\centering
\footnotesize
\setlength{\tabcolsep}{3.5pt}
\renewcommand{\arraystretch}{1.08}
\begin{tabular*}{\textwidth}{@{\extracolsep{\fill}}>{\raggedright\arraybackslash}p{0.22\textwidth} >{\raggedright\arraybackslash}p{0.37\textwidth} >{\raggedright\arraybackslash}p{0.35\textwidth}@{}}
\toprule
Assumption & Geometric meaning & What it prevents \\
\midrule
Mass regularity & Ball mass scales with radius & Nearly invisible branches \\
Min.\ edge length & Every edge has length $\ge \xi\rho$ & Vanishing connectors \\
Truncated chord bound & Distant arcs stay separated & Narrow corridors / tangencies \\
Coarse localization & Search region $K$ has bounded KL & Distant spurious structures \\
\bottomrule
\end{tabular*}
\end{table}

\paragraph{Regular localized graph class $\Gclass(\rho; K, M)$.}
Fix a minimum feature scale $\rho > 0$, analogous to reach on smooth manifolds, together with dimension-free constants $(c_-, c_+, r_0, \lambda, \xi)$ summarized in Table~\ref{tab:assumptions}.
A graph $G$ belongs to $\Gclass(\rho)$ when two regularity conditions hold.
First, \emph{1D mass regularity} requires $c_- r \le \mu_G(B(y, r)) \le c_+ r$ for every $y \in G$ and $r \le r_0$.
Second, \emph{geometric separation} requires every canonical edge and vertex-free circle to have length at least $\xi\rho$, together with the truncated chord bound
\begin{equation}
  \|x - y\| \ge \lambda \min\{d_G(x, y),\, \xi\rho\} \qquad (x, y \in G).
  \label{eq:chord}
\end{equation}
Finally, $G$ belongs to the localized class $\Gclass(\rho; K, M)$ if $G \in \Gclass(\rho)$, $K \supseteq G^{(\rho)}$, and the coarsest smoothed law satisfies $\sup_{x \in K}\KL(\mathcal{N}(x, S^2 I_D)\|p_S) \le M$ (Appendix~\ref{app:energy}).

\section{Exact Multi-Scale Resolution and Moment-Matched Obstructions}
\label{sec:resolution}

We begin by expressing the pairwise minimax risk as an exact Gaussian heat-flow integral.

\begin{figure}[t]
  \centering
\begin{tikzpicture}[
  x=0.955cm, y=1cm,
  >={Latex[length=3.1pt, width=2.0pt]},
  lbl/.style={font=\scriptsize, text=tikzink},
  sublbl/.style={font=\scriptsize, text=tikzslate},
  hdr/.style={font=\scriptsize\bfseries, text=tikzink}
]
  \fill[tikzemerald!7] (2.98, 1.53) -- (5.06, 1.53) -- (4.50, 1.32) -- (2.36, 1.32) -- cycle;

  \begin{scope}[shift={(1.36, 1.96)}]
    \draw[tikzframe, line width=0.45pt] (-0.84, 0) -- (0.84, 0);
    \draw[tikznavy, line width=0.95pt, smooth, samples=48, domain=-0.82:0.82]
      plot (\x, {0.26*exp(-((\x+0.48)/0.125)^2) + 0.26*exp(-((\x-0.48)/0.125)^2)});
    \draw[tikzvermilion, dash pattern=on 2.6pt off 1.4pt, line width=0.9pt, smooth, samples=38, domain=-0.42:0.42]
      plot (\x, {0.52*exp(-(\x/0.125)^2)});
    \node[hdr, anchor=south, text height=6pt, text depth=1.5pt] at (0, 0.54) {Fine-scale separation};
    \node[sublbl, anchor=north, text height=6pt, text depth=1.8pt] at (0, -0.04) {Negligible overlap};
  \end{scope}

  \begin{scope}[shift={(4.02, 1.96)}]
    \fill[tikzemerald!8, rounded corners=2pt] (-1.04, -0.43) rectangle (1.04, 0.92);
    \draw[tikzframe, line width=0.45pt] (-0.84, 0) -- (0.84, 0);
    \draw[tikznavy, line width=0.95pt, smooth, samples=48, domain=-0.82:0.82]
      plot (\x, {0.24*exp(-((\x+0.35)/0.33)^2) + 0.24*exp(-((\x-0.35)/0.33)^2)});
    \draw[tikzvermilion, dash pattern=on 2.6pt off 1.4pt, line width=0.9pt, smooth, samples=48, domain=-0.82:0.82]
      plot (\x, {0.48*exp(-(\x/0.33)^2)});
    \node[hdr, text=tikzemerald!82!black, anchor=south, text height=6pt, text depth=1.5pt] at (0, 0.54) {Informative band};
    \node[sublbl, text=tikzemerald!78!black, anchor=north, text height=6pt, text depth=1.8pt] at (0, -0.04) {Overlap, $u_p \neq u_q$};
  \end{scope}

  \begin{scope}[shift={(6.68, 1.96)}]
    \draw[tikzframe, line width=0.45pt] (-0.84, 0) -- (0.84, 0);
    \draw[tikznavy, line width=0.95pt, smooth, samples=44, domain=-0.82:0.82]
      plot (\x, {0.34*exp(-(\x/0.62)^2)});
    \draw[tikzvermilion, dash pattern=on 2.6pt off 1.4pt, line width=0.9pt, smooth, samples=44, domain=-0.82:0.82]
      plot (\x, {0.36*exp(-(\x/0.59)^2)});
    \node[hdr, anchor=south, text height=6pt, text depth=1.5pt] at (0, 0.54) {Coarse blurring};
    \node[sublbl, anchor=north, text height=6pt, text depth=1.8pt] at (0, -0.04) {$p_\sigma \approx q_\sigma$};
  \end{scope}

  \draw[tikznavy, line width=0.95pt] (5.66, 1.38) -- (5.96, 1.38)
    node[sublbl, anchor=west, inner sep=2pt] {$p_\sigma$};
  \draw[tikzvermilion, dash pattern=on 2.6pt off 1.4pt, line width=0.9pt] (6.48, 1.38) -- (6.78, 1.38)
    node[sublbl, anchor=west, inner sep=2pt] {$q_\sigma$};

  \fill[tikzemerald!9] (2.36, 0.00) rectangle (4.50, 1.32);
  \draw[tikzemerald!45, densely dotted, line width=0.50pt] (2.36, 0.00) -- (2.36, 1.32);
  \draw[tikzemerald!45, densely dotted, line width=0.50pt] (4.50, 0.00) -- (4.50, 1.32);

  \draw[tikzslate!65, densely dashed, line width=0.55pt] (3.107, 0.00) -- (3.107, 1.06);

  \draw[->, tikzink, line width=0.56pt] (0.68, 0.00) -- (7.52, 0.00)
    node[lbl, anchor=west, inner sep=3.0pt] {$\log\sigma$};
  \draw[->, tikzink, line width=0.56pt] (0.68, 0.00) -- (0.68, 1.38);
  \draw[tikzink, line width=0.52pt] (0.62, 1.16) -- (0.68, 1.16);

  \node[sublbl, anchor=east, inner sep=2.5pt] at (0.62, 1.16) {$\log 2$};
  \node[sublbl, anchor=east, inner sep=2.5pt] at (0.62, 0.00) {$0$};

  \draw[tikznavy, line width=1.35pt, smooth] plot coordinates {
    (0.680,1.160) (0.960,1.160) (1.240,1.160) (1.520,1.159) (1.800,1.152)
    (2.080,1.125) (2.360,1.060) (2.640,0.945) (2.920,0.787) (3.200,0.609)
    (3.480,0.440) (3.760,0.299) (4.040,0.193) (4.320,0.119) (4.600,0.071)
    (4.880,0.041) (5.160,0.023) (5.440,0.013) (5.720,0.007) (6.000,0.004)
    (6.280,0.002) (6.560,0.001) (6.840,0.001) (7.120,0.000) (7.400,0.000)
  };

  \draw[tikzemerald, line width=1.40pt, smooth] plot coordinates {
    (0.680,0.000) (0.960,0.000) (1.240,0.001) (1.520,0.014) (1.800,0.079)
    (2.080,0.248) (2.360,0.518) (2.640,0.804) (2.920,0.995) (3.107,1.034)
    (3.200,1.026) (3.480,0.909) (3.760,0.714) (4.040,0.513) (4.320,0.344)
    (4.600,0.219) (4.880,0.133) (5.160,0.079) (5.440,0.045) (5.720,0.025)
    (6.000,0.014) (6.280,0.007) (6.560,0.004) (6.840,0.002) (7.120,0.001) (7.400,0.001)
  };

  \filldraw[fill=tikzemerald, draw=white, line width=0.5pt] (3.107, 1.034) circle (1.45pt);
  \filldraw[fill=tikznavy, draw=white, line width=0.5pt] (3.107, 0.669) circle (1.35pt);

  \node[lbl, text=tikznavy, font=\scriptsize\bfseries, anchor=north] at (1.38, 1.04) {$J_{1/2}(\sigma)$};
  \node[lbl, text=tikzemerald!85!black, font=\scriptsize, anchor=west] at (4.62, 0.72)
    {$I_{1/2}(\sigma) = -\dfrac{\dd J_{1/2}}{\dd\log\sigma}$};
  \draw[tikzemerald!55, line width=0.45pt] (4.08, 0.56) -- (4.58, 0.68);

  \node[sublbl, anchor=north, inner ysep=0.8pt, text height=6pt, text depth=1.5pt] at (1.44, -0.05) {$\sigma \ll \text{gap}$};
  \node[sublbl, text=tikzemerald!82!black, font=\scriptsize\bfseries, anchor=north, inner ysep=0.8pt, text height=6pt, text depth=1.5pt] at (3.43, -0.05) {Informative band};
  \node[sublbl, anchor=north, inner ysep=0.8pt, text height=6pt, text depth=1.5pt] at (5.78, -0.05) {$\sigma \gg \text{feature}$};
\end{tikzpicture}
  \caption{\textbf{JS heat flow at $t = 1/2$.} Spatial overlap and score disagreement jointly concentrate information at intermediate scales for parallel lanes versus a midline.}
  \label{fig:tikz-heatflow}
\end{figure}
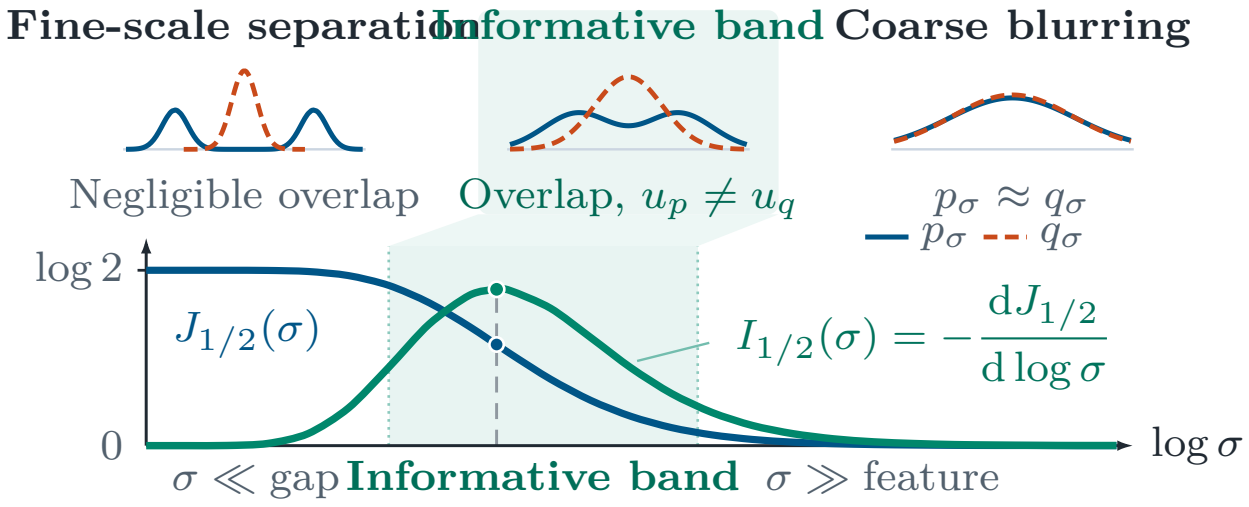

\paragraph{Scale localization and the optimal mixture.}
Consider two parallel lanes competing against a single midline lane (Figure~\ref{fig:tikz-heatflow}).
At coarse scales, the smoothed densities and scores nearly agree.
At very fine scales, most of their probability mass lies in nearly disjoint regions, so a shared score achieves exponentially small error under both laws.
Substantial conflict occurs only at intermediate scales where the smoothed laws overlap yet require different denoising predictions.
Mixing the two clean laws gives a shared predictor whose optimal mixing weight balances their integrated errors across the noise window.
For a fixed weight, the weighted Jensen--Shannon (JS) divergence measures how much a noisy observation reveals about its source graph.
The rate at which smoothing erases this information determines the cost of sharing a score.
Formally, let $G, H \subset \R^D$ be compact embedded metric graphs with smoothed densities $p_\sigma, q_\sigma$ and mixture $m_t(\cdot, \sigma) := t p_\sigma + (1-t) q_\sigma$ for $t \in [0, 1]$.
Define the weighted JS divergence and scale information density by
\begin{align}
  J_t(\sigma) &:= t\,\KL(p_\sigma \| m_t) + (1-t)\,\KL(q_\sigma \| m_t), \nonumber\\
  I_t(\sigma) &:= \int_{\R^D} \frac{t(1-t)\, p_\sigma q_\sigma}{m_t}\,\|u_p - u_q\|^2\,\dd z.
  \label{eq:js-it}
\end{align}

\begin{theorem}[Exact multi-scale resolution and JS heat flow]
\label{thm:resolution}
For the compact embedded metric graphs $G, H$ above, the pairwise minimax risk satisfies
\begin{equation}
  R_\Lambda^2(G, H)
  = \max_{t \in [0,1]} \int_s^S I_t(\sigma)\,\dd\Lambda(\sigma),
  \label{eq:minimax-res}
\end{equation}
with Gaussian heat-flow identity $I_t(\sigma) = -\frac{\dd}{\dd\log\sigma} J_t(\sigma)$.
At any maximizer $t^*$, the infimum in \eqref{eq:pairwise-res} is attained by the exact mixture diffusion score $v_{t^*}(z, \sigma) = \sigma \nabla_z \log m_{t^*}(z, \sigma)$. Under the log-uniform schedule on $[s, S]$, $R_{\log}^2(G, H) = \max_{t \in [0,1]}\{J_t(s) - J_t(S)\} / \log(S/s)$.
All of these identities hold for any two compactly supported Borel probability measures, including point masses (we write $J_t(p_\sigma, q_\sigma)$ when specifying the pair explicitly).
\end{theorem}

The proof is given in Appendix~\ref{app:thm1}.
Equation~\eqref{eq:js-it} formalizes the two-sided collapse in Figure~\ref{fig:tikz-heatflow}: the scale information density vanishes at coarse scales as score disagreement fades, and at fine scales as spatial overlap disappears.
For parallel lanes, the shared minimax risk stays bounded as the noise floor vanishes, whereas the asymmetric cross-risk of evaluating one graph's exact score on the other diverges for $0 \le a \le 2$ (Appendix~\ref{app:thm1}).
Because the optimal mixture score is itself the exact score of a clean mixture, restricting the oracle to exact diffusion score fields leaves the pairwise minimax risk unchanged.

\paragraph{Why moment matching is needed.}
Deleting a small loop shifts the local mean and covariance, leaving a discrepancy that remains visible even after coarse smoothing blurs the loop away.
To make two distinct topologies hard to distinguish, we construct an alternative decoration that preserves these low-order statistics.

Specifically, we attach two symmetric decorations of small total mass to a shared backbone with curved stalks (Figure~\ref{fig:hero}a, Appendix~\ref{app:witness}): two small circles in $G_{\mathrm{loop}}(\rho)$ versus two vertical segments in $G_{\mathrm{bar}}(\rho)$.
Choosing the segment positions and lengths matches the aggregate second moments of the circles.
Central symmetry simultaneously cancels all odd moments, so the two decoration laws agree through third order.
The first mismatch appears at fourth order, and the quadratic bound on JS divergence squares its contribution.
Under coarse smoothing, the graph-level JS divergence therefore decays with the eighth power of the ratio between feature scale and noise scale, yielding the matching minimax rate for exponents below eight.

\begin{proposition}[Connected moment-matched obstruction]
\label{prop:witness}
For every $D \ge 2$ and $0 < \rho \le 1/10$, the connected pair $(G_{\mathrm{loop}}(\rho), G_{\mathrm{bar}}(\rho))$ belongs to $\Gclass(\rho)$ with uniform dimension-free constants, satisfying $\beta_0 = 1$, $\beta_1(G_{\mathrm{loop}}) = 2$, and $\beta_1(G_{\mathrm{bar}}) = 0$.
For all $t \in [0, 1]$, $\sigma > 0$, and power-law schedules with $0 \le a < 8$,
\begin{gather}
  J_t(\sigma) \le \rho \min\{\log 2,\, 512(\rho/\sigma)^8\}, \label{eq:witness-js}\\
  R_\Lambda^2\bigl(G_{\mathrm{loop}}(\rho), G_{\mathrm{bar}}(\rho)\bigr) \le \tilde C_a C_a \rho^{a+1}, \label{eq:witness-rate}
\end{gather}
where $\tilde C_a > 0$ depends only on $a$ (explicit values in Appendix~\ref{app:witness}).
\end{proposition}

Whenever the localized class contains this pair and the schedule exponent is below eight, the optimal shared score fits both topologies within the risk budget~\eqref{eq:witness-rate}.
This yields an upper bound on the critical resolution risk (Figure~\ref{fig:hero}b).

\paragraph{Extending to arbitrary exponents via a notched circle.}
Matching through third order with piecewise-uniform densities covers exponents below eight.
To cover any fixed nonnegative exponent, take a full circle attached to a shared stem and cut a tiny notch opposite the junction, breaking the cycle into a tree.
Smoothly redistributing probability mass along the remaining arc with uniformly bounded density ratios cancels any prescribed finite number of moments.
The resulting pair stays inside the same regular class with uniform dimension-free constants.
Whenever the localized class contains this notched-circle pair, the matching upper bound extends to every fixed nonnegative exponent (Proposition~\ref{prop:arbitrary-k}, Appendix~\ref{app:witness}).

\section{Support Recovery from Population $L^2$ Risk}
\label{sec:energy}

Section~\ref{sec:resolution} asked when two competing graphs can share a score.
We now turn the same principle into a black-box recovery test: can an accurate score for the graph also fit a point mass at a distant candidate?
Pointwise score thresholding and ridge tracing fail here for two reasons.
Average squared error allows arbitrarily large score spikes on negligible-mass sets, and even the exact score cancels along a symmetric corridor midline, inviting false bridges.

\begin{figure}[t]
  \centering
  \resizebox{\textwidth}{!}{\input{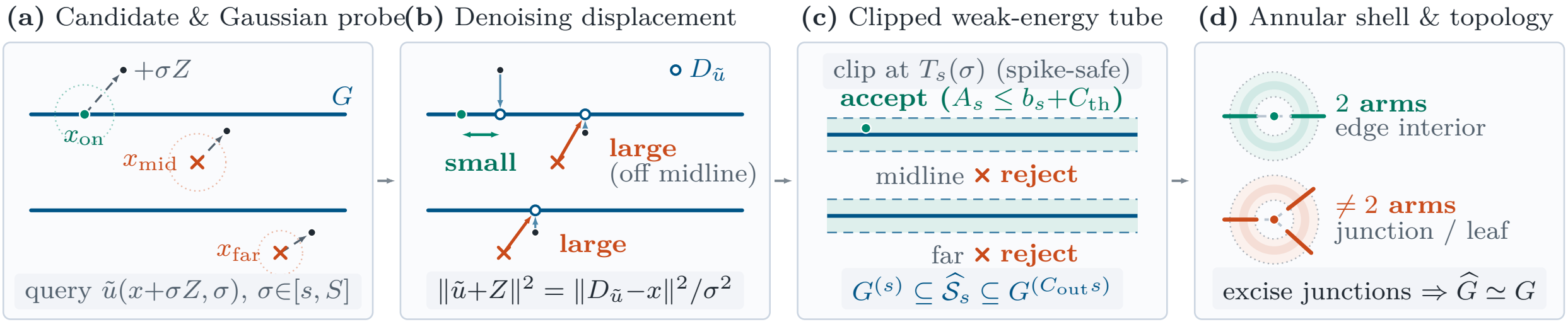}}
  \caption{\textbf{From noisy score queries to discrete topology.} (a)~Gaussian probes perturb candidate sites on and off the graph. (b)~Denoising exposes the corridor-midline offset even where the pointwise score vanishes. (c)~Clipping limits the influence of local score spikes on the tube test. (d)~Counting arms in a thick annular shell distinguishes edge interiors from junctions and endpoints.}
  \label{fig:tikz-cover}
\end{figure}

\paragraph{Denoising displacement.}
Rather than evaluating $\tilde u$ at a candidate $x$ directly, we perturb $x$ with Gaussian noise to $x + \sigma Z$, where $Z \sim \mathcal{N}(0, I_D)$ and \mbox{$\sigma \in [s, S]$}, and apply the learned denoiser $D_{\tilde u}(z, \sigma) := z + \sigma \tilde u(z, \sigma)$ (Figure~\ref{fig:tikz-cover}a--b).
When the candidate lies on the graph, denoising typically stays close to it.
When the candidate lies away from the graph, an accurate denoiser pulls the perturbed point toward the support, creating a large displacement.
Measuring this squared displacement in units of $\sigma$ gives the exact identity
\begin{equation}
  \|\tilde u(x + \sigma Z, \sigma) + Z\|^2
  = \frac{\|D_{\tilde u}(x + \sigma Z, \sigma) - x\|^2}{\sigma^2}.
  \label{eq:displacement}
\end{equation}

On a straight line at normal distance $d$, the expected squared residual~\eqref{eq:displacement} equals $1 + d^2/\sigma^2$.
Motion along the tangent contributes a constant baseline, while the normal offset grows rapidly at finer scales.
Even on a symmetric corridor midline where the pointwise score vanishes, Gaussian perturbations land closer to one branch than the other.
The denoiser then snaps toward the nearer branch and exposes the offset from the support (Figure~\ref{fig:tikz-cover}b).

\paragraph{Point-mass view and exact KL identity.}
Let $f_{\sigma,x}$ denote the Gaussian probe law of $x + \sigma Z$.
Because a Gaussian-smoothed point mass at $x$ has normalized score $-Z$ at $x + \sigma Z$, the denoising residual also measures how closely the oracle fits a point mass at that site.
This links support membership directly to the heat-flow framework of Section~\ref{sec:resolution}.
Under the exact score, the relative de Bruijn identity expresses the scale-integrated residual as a KL drop across noise scales (Appendix~\ref{app:energy}),
\begin{align}
  &\int_s^S \E_Z\bigl[\|u_p(x+\sigma Z,\sigma) + Z\|^2\bigr]\,\dd\log\sigma \nonumber\\
  &\qquad = \KL(f_{s,x}\|p_s) - \KL(f_{S,x}\|p_S).
  \label{eq:exact-kl}
\end{align}
Within distance $s$ of the graph, this exact energy stays within a dimension-free constant of $\log(S/s)$.

\paragraph{Clipping local outliers.}
With a learned score, rare local spikes can still inflate the unclipped expectation even near the graph (Appendix~\ref{app:energy}).
We clip each squared residual at $T_s(\sigma) := 64[c_T + \log(\sigma/s)]$, for a constant $c_T > 0$ specified in Theorem~\ref{thm:energy}, limiting outliers while permitting larger residuals at coarser scales.
For $x \in K$, define the probe-averaged \emph{truncated weak denoising energy}, or \emph{weak energy}, by
\begin{equation}
\begin{aligned}
  A_s(x) := \int_s^S \E_Z\bigl[\min\bigl\{
    &\|\tilde u(x+\sigma Z, \sigma) + Z\|^2, \\
    &T_s(\sigma)\bigr\}\bigr]\,\dd\log\sigma,
\end{aligned}
\label{eq:trunc-energy}
\end{equation}
and set $A_s(x) := +\infty$ outside $K$.
Unlike the global population risk in \eqref{eq:excess-risk}, weak energy probes one candidate site locally using only black-box score queries.

\begin{theorem}[Recovering a tubular cover from average score error]
\label{thm:energy}
Let $G$ satisfy uniform 1D mass regularity inside a localization region $K \supseteq G^{(s)}$ with $\sup_{x \in K}\KL(f_{S,x}\|p_S) \le M$.
Write $b_s := \log(S/s)$ and let $B_s$ be the excess risk in \eqref{eq:excess-risk} with $\dd\Lambda = \dd\log\sigma$. Under log-uniform weighting, $B_s = b_s L_{\log}$.
There exist explicit constants $C_{\mathrm{th}}, C_{\mathrm{out}}, c_T, c_* > 0$ depending only on $(c_-, c_+, r_0, S, M)$ and independent of $D$ such that \mbox{whenever} $B_s \le c_* s$,
\begin{equation}
\begin{aligned}
  \widehat{\mathcal{S}}_s &:= \{x \in K : A_s(x) \le b_s + C_{\mathrm{th}}\}, \\
  G^{(s)} &\subseteq \widehat{\mathcal{S}}_s \subseteq G^{(C_{\mathrm{out}} s)}.
\end{aligned}
\label{eq:energy-sandwich}
\end{equation}
Moreover, $A_s(x) \le b_s + C_{\mathrm{th}} - 1$ on $G^{(s)}$ and $A_s(x) \ge b_s + C_{\mathrm{th}} + 1$ outside $G^{(C_{\mathrm{out}} s)}$, even when $\|\tilde u - u_p\|_\infty = \infty$.
\end{theorem}

Thus the accepted sublevel set lies between two concentric tubes around the graph (Figure~\ref{fig:tikz-cover}c; proof in Appendix~\ref{app:energy}).
Subsequent reconstruction tolerates either decision inside the buffer between the inner and outer tubes.

\paragraph{Why the proof is dimension-free.}
\begin{itemize}
\setlength{\itemsep}{1pt}
\item \emph{Near the graph.} The probe and smoothed graph density share the same Gaussian decay in normal directions. Their integrated density-ratio moment therefore depends only on one-dimensional mass along the graph, while clipping bounds local score errors.
\item \emph{Away from the graph.} Can a score fit the graph well and still assign low energy to a distant point? Giving the point mass relative weight $\alpha = \kappa s$ and setting $t = \alpha/(1+\alpha)$ in Theorem~\ref{thm:resolution} yields
\begin{equation}
  A_s(x) + \frac{B_s}{\alpha}
  \ge \frac{J_t(f_{s,x}, p_s) - J_t(f_{S,x}, p_S)}{t} - 1,
  \label{eq:main-reject}
\end{equation}
where clipping costs at most $1$ (Appendix~\ref{app:energy}). Outside the outer tube, the fine-scale term exceeds $\log(1/(\kappa s)) - 1$. Choosing $\kappa$ small enough lets this lower bound exceed $b_s$ by enough to absorb the coarse bound $M$, the score error $B_s/\alpha$, clipping, and the rejection margin.
\end{itemize}

\section{Global Homeomorphism and Sharp Resolution Law}
\label{sec:global}

\paragraph{From a tubular cloud to the canonical multigraph.}
Take a noisy point cloud around a Y-shaped graph (Figure~\ref{fig:tikz-cover}d).
Intersecting it with a single sphere is sensitive to boundary noise.
At fine resolution, a thick annular shell reliably detects three arms near the junction and two along an edge interior.
Clustering points with an arm count other than two locates the junction, and excising its neighborhood isolates the incident edges.

More generally, let $P \subset \R^D$ be a finite cloud within Hausdorff distance $d_H(P, G) \le h$, where $h$ is a sufficiently small fraction of $\lambda\xi\rho$.
We adapt annular metric-graph reconstruction \citep{aanjaneya2012metric,lecci2014metric} to ambient point clouds under the truncated chord bound~\eqref{eq:chord}.
Lemma~\ref{lem:cover} (Appendix~\ref{app:cover}) then recovers the canonical multigraph, including vertex-free circles and multiple components, as an injective polygonal realization $\widehat G \simeq G$ with $d_H(\widehat G, G) < 3h$.

\paragraph{Choosing the reconstruction scale.}
We probe down to an effective scale $r := \tau\rho$ for a small fixed $\tau > 0$, provided $s \le r < S$.
Let $B_r$ denote the excess risk~\eqref{eq:excess-risk} integrated against $\dd\log\sigma$ on $[r, S]$.
Applying Theorem~\ref{thm:energy} on $[r, S]$ to any finite $r$-cover $\mathcal{C} \subset K$ of $G$ produces an accepted cloud $P$ with Hausdorff error at most $h := C_{\mathrm{out}} r$ whenever $B_r \le c_* r$.
Choosing $\tau$ small enough meets the accuracy threshold required by Lemma~\ref{lem:cover}.

\paragraph{Matching the resolution rate.}
For $a \ge 0$, the power-law schedule assigns weight at least $C_a r^a$ per unit log scale throughout $[r, S]$.
The risk budget in Theorem~\ref{thm:matching} therefore suffices for the tube test since
\begin{equation*}
  B_r \le \frac{L_{p,\Lambda}(\tilde u)}{C_a r^a} \le c_* r, \qquad r = \tau\rho.
\end{equation*}
To see why constructive recovery lower-bounds the critical resolution risk, take a common cover of two non-homeomorphic graphs.
If one score field met the recovery guarantee for both, the same decoder would have to output two distinct topologies from identical inputs.
Conversely, the moment-matched pairs of Section~\ref{sec:resolution} give the matching upper bound.

\begin{figure}[t]
  \centering
  \includegraphics[width=\textwidth]{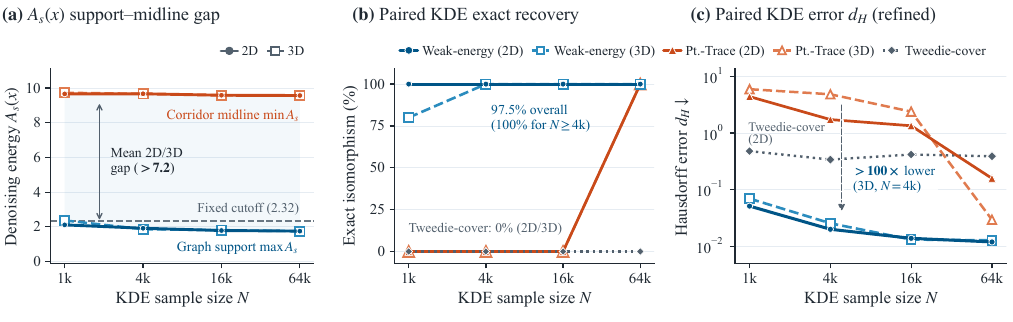}
  \caption{\textbf{Finite-sample KDE stability across paired 2D and 3D trials.} All methods share identical samples and empirical KDE score fields. (a)~Weak energy maintains clear support-to-midline separation across sample sizes. (b)~Exact graph isomorphism vs.\ sample size $N$: finite-sample score spikes break pointwise reconstruction below $N = 64\text{k}$, whereas weak energy succeeds on 39 of 40 trials. (c)~Hausdorff error $d_H$ after geometric refinement, where refined weak energy consistently improves over pointwise reconstruction across sample sizes.}
  \label{fig:kde}
\end{figure}

\begin{theorem}[Global homeomorphism and sharp $\rho^{a+1}$ law]
\label{thm:matching}
On $\mathfrak{G} := \Gclass(\rho; K, M)$, let $C_{\mathrm{out}}, c_* > 0$ be the dimension-independent constants of Theorem~\ref{thm:energy}.
There exists an explicit dimension-independent constant $\tau > 0$ such that for any fixed power-law schedule $\dd\Lambda(\sigma) = C_a \sigma^a\,\dd\log\sigma$ with $a \ge 0$ and noise floor $s \le r := \tau\rho < S$, whenever
\begin{equation}
  L_{p,\Lambda}(\tilde u) \le c_* \tau^{a+1} C_a \rho^{a+1},
  \label{eq:matching-upper}
\end{equation}
evaluating $A_r$ on any finite $r$-cover $\mathcal{C} \subset K$ of $G$ followed by Lemma~\ref{lem:cover} returns $\widehat G \simeq G$ with $d_H(\widehat G, G) < 3 C_{\mathrm{out}} r$.
Moreover, for every fixed $a \ge 0$, there exist $a$-dependent constants $\rho_a, \tilde C_a > 0$ (independent of $D$) such that whenever $0 < \rho \le \rho_a$ and $\mathfrak{G}$ contains the corresponding connected witness pair (Proposition~\ref{prop:witness} for $a < 8$, or Proposition~\ref{prop:arbitrary-k} for general $a \ge 0$),
\begin{equation}
  c_* \tau^{a+1} C_a \rho^{a+1}
  \le \delta_\Lambda(\mathfrak{G})
  \le \tilde C_a C_a \rho^{a+1}.
  \label{eq:matching-twosided}
\end{equation}
\end{theorem}

\paragraph{Interpretation.}
Theorem~\ref{thm:matching} separates two sources of difficulty in recovering small topological features.
A short connector or small loop carries only a small fraction of the total probability mass, while the intermediate noise band that resolves it receives only the schedule weight near that feature scale.
Their product sets the critical resolution risk.
Coarse-weighted schedules therefore demand sharply smaller average score error to preserve fine topology.

\paragraph{Scope and constants.}
Both witness families lie inside a shared enclosing ball with explicit coarse localization bounds (Appendices~\ref{app:witness} and~\ref{app:energy}).
Theorem~\ref{thm:matching} establishes the sharp resolution rate with dimension-free risk constants, and Appendices~\ref{app:energy}--\ref{app:cover} give a randomized-quadrature instantiation whose per-site cost is independent of ambient dimension.
Total query count scales with cover size, which may require an ambient net when the graph location is unknown.
The polygonal realization in Appendix~\ref{app:cover} guarantees finite termination, while our KDE trials use a practical annular extractor and our neural experiments use a fast ball-cover extractor (Appendix Table~\ref{tab:app-impl}).

\section{Experiments}
\label{sec:exp}

Our experiments follow the progression of Sections~\ref{sec:resolution}--\ref{sec:global}, testing analytic scale localization, kernel-score robustness, and learned neural score networks.
All practical candidate proposals, quadrature rules, and graph extractors approximate the same weak-energy functional~\eqref{eq:trunc-energy}, as summarized in Appendix Table~\ref{tab:app-impl}.

\subsection{Q1: At Which Noise Scales Is Topology Distinguishable?}
\label{sec:exp-res}

High-order quadrature across diverse non-homeomorphic graph pairs confirms Theorem~\ref{thm:resolution}'s heat-flow identities to numerical precision (Appendix Table~\ref{tab:app-res}) and reveals a nonmonotonic dependence on feature separation.
On parallel corridors, shared minimax risk peaks at intermediate spacing and collapses at both extremes.
Closely spaced lanes blur together under coarse smoothing, whereas widely separated lanes let a single shared score fit each branch locally.
As the noise floor shrinks under quadratic schedule weighting, shared minimax risk stabilizes in line with the fine-scale collapse of distinguishing information, while asymmetric cross-risk keeps growing.

In Figure~\ref{fig:hero}b, embedding the planar pair of Proposition~\ref{prop:witness} across multiple ambient dimensions reproduces the predicted dimension-independent power-law slopes.
We also test PendantLoop-2D against its centroid-matched collinear tree under linear interpolation toward the optimal shared mixture score (Appendix Table~\ref{tab:app-mixture}).
Our decoder fails before reaching the pairwise threshold, and at the optimal shared mixture it returns the union of both graphs.
Together, these results show that topological signal concentrates in an intermediate noise band near the feature scale and decays at the predicted power-law rate.

\subsection{Q2: Can Gaussian Probing Tolerate Localized Score Errors?}
\label{sec:exp-kde}

Paired kernel density estimation trials on multi-component planar and three-dimensional graphs expose two failure modes of pointwise decoding on identical empirical score fields (Figure~\ref{fig:kde} and Appendix Table~\ref{tab:app-kde}).
Between symmetric parallel branches, opposing normal components cancel along the midline.
Score-norm baselines therefore place false bridges on every trial, and posterior-mean baselines do so on nearly every trial.
At moderate sample sizes, finite-sample score spikes also fragment pointwise reconstructions.

Weak energy avoids both failures.
Across sample sizes and dimensions, Gaussian probing maintains clean separation between graph support and corridor midlines (Figure~\ref{fig:kde}).
It delivers near-perfect exact reconstruction with zero false bridges and consistently lower Hausdorff error after geometric refinement.
Matched-budget factorial ablations in Appendix Table~\ref{tab:app-mech} isolate each ingredient's mechanism.
Single-scale perturbations break midline symmetry and remove false bridges, but they blur heterogeneous feature scales.
Multi-scale integration accommodates varying scales, while logarithmic clipping stops narrow-band score spikes from discarding genuine support sites.

\subsection{Q3: Does the Resolution Law Explain Learned-Score Recovery?}
\label{sec:exp-dsm}

\begin{table}[t]
\caption{\textbf{Topology extraction from trained log-uniform DSM networks (2D, 3D, 8D).} Excess risk $L_p = L_{\log}$, exact canonical isomorphism, and Hausdorff error $d_H$ (mean$\,{\pm}\,$SD) on identical networks and ball-cover extraction: Weak-Energy Cover (Ours), query-matched $1{\times}Q$ probability-flow ODE (PF), and $1{\times}Q$ Zero-Cover (score-norm baseline; $^\dagger$empty on all 8D runs).}
\label{tab:neural-dsm}
\centering
\footnotesize
\setlength{\tabcolsep}{1.5pt}
\renewcommand{\arraystretch}{1.10}
\begin{tabular*}{0.92\textwidth}{@{\extracolsep{\fill}}l r@{\hspace{12pt}} ccc@{\hspace{12pt}} rr@{}}
\toprule
 & & \multicolumn{3}{c@{\hspace{12pt}}}{Exact Iso.$\uparrow$} & \multicolumn{2}{c@{}}{Hausdorff $d_H\downarrow$} \\
\cmidrule(r{12pt}){3-5}\cmidrule{6-7}
Graph & $L_p\downarrow$ & Ours & PF & Zero & \multicolumn{1}{c}{Ours} & \multicolumn{1}{c@{}}{PF} \\
\midrule
Urban-2D & 0.0027 & \textbf{5/5} & 2/5 & 0/5 & \textbf{\pmval{0.070}{0.009}} & \pmval{0.126}{0.045} \\
Vasc.-2D & 0.0057 & \textbf{5/5} & 0/5 & 0/5 & \textbf{\pmval{0.100}{0.014}} & \pmval{0.152}{0.014} \\
Arbor-3D & 0.0091 & \textbf{3/5} & 0/5 & 0/5 & \textbf{\pmval{0.102}{0.043}} & \pmval{0.143}{0.054} \\
Loops-8D & 0.0130 & \textbf{3/3} & 0/3 & 0/3$^\dagger$ & \textbf{\pmval{0.161}{0.009}} & \pmval{0.251}{0.028} \\
\bottomrule
\end{tabular*}\par
\vspace{3pt}
\begin{minipage}{0.92\textwidth}
{\raggedright\scriptsize Query budget $Q{\approx}65\text{k}$ score calls; Appendix Tables~\ref{tab:app-budget}--\ref{tab:app-decoder} give full budgets, probe diagnostics, sensitivity, and ablations.\par}
\end{minipage}
\end{table}

\begin{figure}[t]
  \centering
  \includegraphics[width=0.68\textwidth]{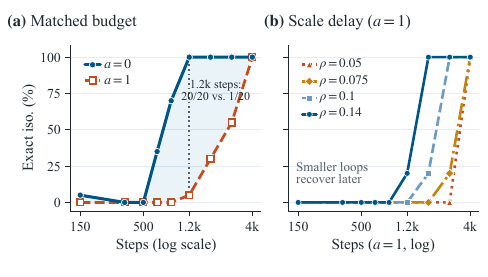}
  \caption{\textbf{Noise-schedule weighting on PendantLoop-2D.} (a)~Along the matched 4,000-step trajectory, coarse weighting ($a = 1$) lags log-uniform weighting ($a = 0$) across four loop scales, separating $20/20$ vs.\ $1/20$ at 1,200 steps before both reach $20/20$ by 4,000 steps. (b)~Under $a = 1$, smaller loops recover later, matching the predicted schedule penalty; full results appear in Appendix Figure~\ref{fig:app-pendant} and Table~\ref{tab:app-pendant}.}
  \label{fig:pendant}
\end{figure}

We train residual Fourier score networks under log-uniform DSM on four multigraphs summarized in Table~\ref{tab:neural-dsm}: UrbanGrid-2D, VascularTree-2D, NeuralArbor-3D (Appendix Figure~\ref{fig:arbor3d}), and full-rank EmbeddedLoops-8D.

\paragraph{Training dynamics and support separability.}
On UrbanGrid-2D, raw DSM validation loss levels off early near its Bayes floor, yet excess score risk keeps falling as exact topology recovery climbs to a high plateau (Figure~\ref{fig:hero}c).
Across all trained networks and ambient dimensions, independent weak-energy probes maintain clear positive separation between support and off-support points (Appendix Table~\ref{tab:app-probes}).
A fixed cutoff accepts nearly every support probe and rejects every off-support probe, even on the few three-dimensional runs where downstream graph assembly is imperfect.

\paragraph{Extraction vs.\ sampling and decoder ablations.}
Sharing identical trained networks, query budgets, and ball-cover extraction in Table~\ref{tab:neural-dsm}, Weak-Energy Cover achieves far higher exact isomorphism than probability-flow ODE sampling and Zero-Cover.
It avoids corridor crossings and lowers Hausdorff error relative to probability-flow sampling on every benchmark.
Simply drawing more ODE samples hurts topology recovery by introducing spurious cycles (Appendix Table~\ref{tab:app-budget}).
Across thinning and linking sweeps, Weak-Energy Cover stays ahead of ODE sampling, while graph-assembly parameters remain important for exact isomorphism (Appendix Table~\ref{tab:app-sens}).
In Appendix Table~\ref{tab:app-decoder}, stratified Monte Carlo probing slightly improves on the deterministic grid, whereas removing weak-energy filtering drops recovery and creates severe geometric outliers.
Dropping the score-norm pre-screen still avoids corridor crossings but leaves excess cycles.

\paragraph{Noise-schedule weighting.}
Controlled PendantLoop-2D runs across loop scales test the resolution law directly (Figure~\ref{fig:pendant}).
Under matched training budgets, log-uniform weighting recovers fine loops much earlier than coarse weighting.
Coarse schedules resolve smaller loops last, and heavier coarse weighting demands far longer training (Appendix Figure~\ref{fig:app-pendant} and Table~\ref{tab:app-pendant}).
Thus excess score risk, weak-energy extraction, and fine-scale schedule weight govern topology recovery in trained diffusion models.

\section{Related Work}
\label{sec:related}

\textbf{Score geometry and information-theoretic diffusion.}
Prior work shows that diffusion scores encode manifold tangents, intrinsic dimension, pullback metrics, projections \citep{stanczuk2024dimension,ventura2025geometric,diepeveen2025pullback,kharitenko2026landing}, and singular tubular or weighted-cone geometry \citep{sakamoto2024tubular,brosse2026boundary,zhao2026weighted}.
\citet{li2026geometry} separate concentration from distribution recovery under uniform score bounds, and \citet{alieva2026support} study how diffusion trajectories approach manifold supports.
These analyses focus on smooth manifolds, local tubular geometry, or uniform score control.
We instead characterize the population mean-square score accuracy over a finite noise window needed to determine global metric-graph topology up to homeomorphism.
Building on mismatched-estimation KL identities and Bayesian minimax regret \citep{guo2005immse,verdu2010mismatched,no2014minimax,kingma2023understanding,kong2023information}, we connect shared-score ambiguity directly to global recovery via Jensen--Shannon heat flow.

\textbf{Moment cancellation and graph reconstruction.}
Moment matching governs mixture convergence rates \citep{chen1995optimal,ho2016convergence} and super-resolution \citep{candes2014superresolution}.
Recently, \citet{dennehy2026weights} showed that intermediate-noise scores identify mixture weights despite clean-score insensitivity, mirroring the two-sided collapse of distinguishing information in our heat-flow identity.
We construct connected moment-matched graph pairs and establish matching recovery rates.
Density ridges \citep{ozertem2011locally,genovese2014ridge} target smooth manifolds, whereas metric-graph and Reeb-graph reconstruction \citep{aanjaneya2012metric,lecci2014metric,fritze2024reeb} and singularity detection \citep{vonrohrscheidt2023topological,lim2025hades} assume an existing point-cloud sample.
Weak energy bridges that gap by turning mean-square-accurate score queries into a tubular cover.
Lemma~\ref{lem:cover} then recovers the canonical multigraph with controlled Hausdorff error (Appendix Table~\ref{tab:app-recon-cmp}).

\section{Conclusion}
\label{sec:conclusion}

A diffusion score with small average denoising error can still lose a short connector or small loop that changes global topology.
Under any fixed nonnegative power-law schedule on localized regular metric graphs, the critical resolution risk scales with feature mass times schedule weight near the feature scale.
The constants are independent of ambient dimension.
A single weighted Jensen--Shannon heat-flow principle drives both bounds, pairing moment-matched obstructions with clipped denoising probes against a virtual point mass.

\bibliographystyle{plainnat}
\bibliography{references}

\clearpage
\phantomsection
\appendix
\raggedbottom
\numberwithin{table}{section}
\numberwithin{figure}{section}
\makeatletter
\setlength{\@fptop}{0pt}
\setlength{\@fpsep}{22pt}
\setlength{\@fpbot}{0pt plus 1fil}
\makeatother

\section*{Notation at a Glance}
\begin{center}
\footnotesize
\begin{tabular}{@{}lll@{}}
\toprule
Notation & Meaning & Location \\
\midrule
$G, \mu_G, G^{(r)}$ & Embedded metric graph, graph measure, and closed $r$-tube & Section~\ref{sec:setup} \\
$\rho, \lambda, \xi$ & Minimum feature scale, chord constant, and edge-length factor & Section~\ref{sec:setup} \\
$s, S, \Lambda, C_a$ & Noise window, power-law schedule, and normalizing constant & Section~\ref{sec:setup} \\
$p_\sigma, u_p, \tilde u$ & Smoothed density, normalized score, and black-box score oracle & Section~\ref{sec:setup} \\
$L_{p,\Lambda}, R_\Lambda^2, \delta_\Lambda$ & Excess risk, pairwise minimax risk, and critical resolution risk & Eqs.~\eqref{eq:excess-risk}--\eqref{eq:critical-risk} \\
$J_t, I_t$ & Weighted Jensen--Shannon divergence and scale information density & Eq.~\eqref{eq:js-it} \\
$f_{\sigma,x}, T_s, A_s$ & Gaussian probe law, residual truncation cap, and weak energy & Section~\ref{sec:energy} \\
$b_s, B_s$ & Log-scale width $\log(S/s)$ and unweighted log-scale excess risk & Theorem~\ref{thm:energy} \\
$\widehat{\mathcal{S}}_s, C_{\mathrm{out}}$ & Weak-energy accepted set and outer-tube factor & Eq.~\eqref{eq:energy-sandwich} \\
$r = \tau\rho,\ h = C_{\mathrm{out}} r$ & Reconstruction probing scale and point-cloud Hausdorff error & Section~\ref{sec:global} \\
$\mathcal{C}, P, \widehat G$ & Finite candidate cover, accepted point cloud, and reconstructed graph & Section~\ref{sec:global}, App.~\ref{app:cover} \\
\bottomrule
\addlinespace[4pt]
\multicolumn{3}{@{}l@{}}{\footnotesize Subscripts $r$ in place of $s$ indicate that the noise window is restricted to $[r, S]$.}
\end{tabular}
\end{center}

\section{Proofs of Proposition~\ref{prop:operational} and Theorem~\ref{thm:resolution}, and Parallel-Branch Specialization}
\label{app:thm1}

\begin{proof}[Proof of Proposition~\ref{prop:operational}]
First take any $\eps \le \delta_\Lambda(\mathfrak{G})$.
For any score oracle $v$, suppose $G, H \in \mathfrak{G}$ both satisfy $L_{p_G,\Lambda}(v) < \eps$ and $L_{p_H,\Lambda}(v) < \eps$.
Then $R_\Lambda^2(G, H) \le \max\{L_{p_G,\Lambda}(v), L_{p_H,\Lambda}(v)\} < \eps \le \delta_\Lambda(\mathfrak{G})$, which by \eqref{eq:critical-risk} forces $G \simeq H$.
Hence the canonical topology of every $G \in \mathfrak{G}$ with $L_{p_G,\Lambda}(v) < \eps$ is uniquely determined by $v$, and defining $\mathcal{D}(v)$ to return that unique topology whenever such a graph exists (and an arbitrary canonical topology otherwise) achieves uniform recovery at level $\eps$; thus $\eps^*_\Lambda(\mathfrak{G}) \ge \delta_\Lambda(\mathfrak{G})$.
Conversely, for any $\eps > \delta_\Lambda(\mathfrak{G})$, the infimum definitions \eqref{eq:pairwise-res}--\eqref{eq:critical-risk} supply non-homeomorphic $G, H \in \mathfrak{G}$ and a shared measurable oracle $v$ with $\max\{L_{p_G,\Lambda}(v), L_{p_H,\Lambda}(v)\} < \eps$.
Because any score-only decoder outputs a single canonical topology $\mathcal{D}(v)$, it cannot satisfy both $\mathcal{D}(v) \simeq G$ and $\mathcal{D}(v) \simeq H$, so uniform recovery fails at level $\eps$.
Therefore $\eps^*_\Lambda(\mathfrak{G}) = \delta_\Lambda(\mathfrak{G})$.
\end{proof}

\paragraph{Proof roadmap for Theorem~\ref{thm:resolution}.}
The proof proceeds in two steps. First, completing the square pointwise in the score oracle $v$ identifies the optimal mixture score $v_t$, and concavity in the mixing weight $t$ equates the minimax risk with $\max_t \int I_t\,\dd\Lambda$. Second, differentiating Gaussian heat flows with respect to $\log\sigma$ yields the identity $I_t(\sigma) = -\dd J_t(\sigma) / \dd\log\sigma$.

\begin{proof}[Proof of Theorem~\ref{thm:resolution}]
Let $m_t(z,\sigma) = t p_\sigma(z) + (1-t) q_\sigma(z)$ and $v_t(z,\sigma) = \sigma \nabla_z \log m_t(z,\sigma) = \frac{t p_\sigma u_p + (1-t) q_\sigma u_q}{m_t}$.
Completing the square pointwise at every $(z,\sigma)$ gives
\begin{equation}
  t p_\sigma \|v - u_p\|^2 + (1-t) q_\sigma \|v - u_q\|^2
  = m_t \|v - v_t\|^2 + \frac{t(1-t) p_\sigma q_\sigma}{m_t}\|u_p - u_q\|^2.
  \label{eq:app-square}
\end{equation}
Integrating against $\dd z\,\dd\Lambda(\sigma)$ yields $\inf_v [t L_p(v) + (1-t) L_q(v)] = F(t) := \int_s^S I_t(\sigma)\,\dd\Lambda(\sigma)$, attained uniquely a.e.\ by $v_t$.
As a pointwise infimum of affine functions of $t$, $F$ is concave on $[0, 1]$ and vanishes at $t \in \{0, 1\}$.
Because $G \cup H$ is compact, Tweedie's posterior formula yields the uniform score-difference bound $\|u_p(z,\sigma) - u_q(z,\sigma)\| \le \diam(G \cup H)/s$ on $\R^D \times [s, S]$.
Hence $F$ is continuous on $[0, 1]$, and dominated convergence justifies differentiating inside the integral at every interior $t \in (0, 1)$.
Because the cross-terms involving $\partial_t v_t$ vanish pointwise by orthogonality in \eqref{eq:app-square}, we obtain $F'(t) = L_p(v_t) - L_q(v_t)$.
If $\max_{t \in [0,1]} F(t) = 0$, then $F \equiv 0$, $R_\Lambda^2(G, H) = 0$, and $u_p = u_q$ a.e.\ under $\Lambda$ by positivity of $p_\sigma, q_\sigma$ (so every $t \in [0, 1]$, including the endpoints $t \in \{0, 1\}$, attains the maximum with $v_t = u_p = u_q$ a.e.).
Otherwise, since $F(0) = F(1) = 0$ and $F$ is continuous on $[0, 1]$, every maximizer lies strictly in the interior $t^* \in (0, 1)$ where $F'(t^*) = 0$, hence $L_p(v_{t^*}) = L_q(v_{t^*}) = F(t^*)$.
For any oracle $v$, $\max\{L_p(v), L_q(v)\} \ge t^* L_p(v) + (1-t^*) L_q(v) \ge F(t^*)$, establishing \eqref{eq:minimax-res}.
Moreover, $m_{t^*} = \phi_\sigma * (t^*\mu_G + (1-t^*)\mu_H)$, so $v_{t^*}$ is the diffusion score of a clean mixture distribution.
The entire derivation requires only compact support of the two clean measures and thus extends verbatim to arbitrary compactly supported Borel probability measures, including point masses.

To relate $I_t$ to $J_t$, let $f_\sigma, p_\sigma$ be Gaussian heat flows of any two compactly supported clean measures and write $u = \log\sigma$, so $\partial_u p_\sigma = \sigma^2 \Delta p_\sigma$ and $\partial_u f_\sigma = \sigma^2 \Delta f_\sigma$.
Differentiating $\KL(f_\sigma \| p_\sigma)$ under the integral sign and integrating by parts gives
\begin{equation}
  \frac{\dd}{\dd u}\KL(f_\sigma \| p_\sigma)
  = \sigma^2 \int_{\R^D} \Bigl[\Delta f_\sigma \log\frac{f_\sigma}{p_\sigma} - f_\sigma \frac{\Delta p_\sigma}{p_\sigma}\Bigr]\dd z
  = -\int_{\R^D} f_\sigma \|\sigma\nabla\log(f_\sigma / p_\sigma)\|^2\,\dd z.
  \label{eq:app-debruijn}
\end{equation}
Compact support ensures polynomial-times-Gaussian tails for $f_\sigma, p_\sigma$ and their first two spatial derivatives on any compact interval $[s, S] \subset (0, \infty)$, with at most linear score growth and quadratic log-density and Laplacian-ratio growth. This justifies differentiation under the integral and vanishing boundary terms, including when either clean measure is a point mass.
For fixed $t$, $m_t$ is itself the heat flow of $t\mu_G + (1-t)\mu_H$; applying \eqref{eq:app-debruijn} to both terms in $J_t(\sigma) = t\KL(p_\sigma \| m_t) + (1-t)\KL(q_\sigma \| m_t)$ and setting $v = v_t$ in \eqref{eq:app-square} yields \eqref{eq:js-it} in the form $I_t(\sigma) = -\dd J_t(\sigma)/\dd\log\sigma$.
Integrating over $\dd\log\sigma$ on $[s, S]$ proves the log-uniform endpoint identity of Theorem~\ref{thm:resolution}.
\end{proof}

\paragraph{Parallel-branch specialization.}
For $G_0 = [-B, B] \times \{0\}^{D-1}$ and $G_L = [-B, B] \times (\{-L, L\} \times \{0\}^{D-2})$ with identical longitudinal probability law and equal branch weights, the shared longitudinal factor cancels so $I_t(\sigma)$ and $J_t(\sigma)$ depend only on the one-dimensional normal cross-section $y = x_\perp / \sigma$ and dimensionless ratio $z = L/\sigma$.
Let $\phi_1^{(1)}$ denote the standard univariate normal density, $q(y) = \phi_1^{(1)}(y)$, and $p_z(y) = \phi_1^{(1)}(y) e^{-z^2/2}\cosh(zy)$, for which $u_{p_z}^\perp - u_q^\perp = z\tanh(zy)$.
Writing $\tilde I_t(z) := I_t(L/z)$, $\tilde J_t(z) := J_t(L/z)$, and $H_2(t) := -t\log t - (1-t)\log(1-t)$, the uniform envelope $p_z q / m_t \le \max(p_z, q)$ and $|\tanh(zy)| \le z|y|$ justify dominated convergence, yielding $\tilde I_t(z)/z^4 \to t(1-t)$ uniformly in $t$ as $z \downarrow 0$.
At large $z$, applying $uw/(u+w) \le \frac{1}{2}\sqrt{uw}$ for $u, w > 0$ together with $\sqrt{t(1-t)} \le 1/2$ yields
\begin{equation*}
  \tilde I_t(z) \le \frac{z^2}{4}\int_\R \sqrt{p_z(y) q(y)}\,\dd y \le \frac{\sqrt{2}}{4}\, z^2 e^{-z^2/8},
\end{equation*}
and similarly $H_2(t) - \tilde J_t(z) \le 4\sqrt{t(1-t)} \int \sqrt{p_z q}\,\dd y \to 0$ as $z \to \infty$, while $\tilde J_t(z) \le t\,\KL(p_z\|q) \le z^2/2 \to 0$ as $z \downarrow 0$.
Thus $\tilde I_t(z)$ vanishes at both fine and coarse extremes, producing two-sided collapse. For each fixed $t \in (0, 1)$ (and hence for $R_\Lambda^2(G_0, G_L)$), the power-law integral $C_a^{-1}\int_s^S I_t(\sigma)\,\dd\Lambda(\sigma) = L^a \int_{L/S}^{L/s} z^{-a} \tilde I_t(z)\,\dd\log z$ remains finite as $s \downarrow 0$ for every $a \ge 0$, scaling in the regime $s \ll L \ll S$ as $L^a$ for $0 \le a < 4$, as $L^4\log(S/L)$ for $a = 4$, and as $L^4 S^{a-4}$ for $a > 4$.
By contrast, the asymmetric cross-risk satisfies $\E_{p_\sigma}\|u_p - u_q\|^2 = z^2 \E_{p_z}[\tanh^2(zY)] \sim L^2/\sigma^2$ as $\sigma \downarrow 0$.
For fixed $L, S$ and any small cutoff $\sigma_0 \in (s, L)$, the fine-scale contribution to the unnormalized integral $L_{p,\Lambda}(u_q)/C_a$ behaves like $L^2 \int_s^{\sigma_0} \sigma^{a-2}\,\dd\log\sigma$, which diverges as a power of $1/s$ for $0 \le a < 2$ and logarithmically at $a = 2$, while remaining finite as $s \downarrow 0$ for $a > 2$.

\section{Proofs of Propositions~\ref{prop:witness} and~\ref{prop:arbitrary-k}}
\label{app:witness}

\paragraph{Proof roadmap.}
We construct the connected witness pair explicitly in a common two-dimensional plane of $\R^D$, choosing bar offsets and half-lengths to match all moments of the circular loops through order three. After verifying uniform 1D mass regularity and the chord condition \eqref{eq:chord}, we bound $J_t$ by conditioning on the shared backbone, expanding the Gaussian likelihood-ratio inner product into moment-tensor differences of order $k \ge 4$, and integrating by parts against $\dd\Lambda$.

\begin{proof}[Proof of Proposition~\ref{prop:witness}]
For two unit circles centered at $({\pm} 2, 0)$ (uniform in arclength), odd moments vanish by central symmetry while the second moments are $\E[x^2] = 2^2 + \frac{1}{2} = \frac{9}{2}$ and $\E[y^2] = \frac{1}{2}$.
For two vertical segments at $x = {\pm} b$ of half-length $\ell$, $\E[x^2] = b^2$ and $\E[y^2] = \ell^2/3$; matching both yields
\begin{equation*}
  b^2 = \frac{9}{2} \implies b = \frac{3}{\sqrt{2}}, \qquad
  \frac{\ell^2}{3} = \frac{1}{2} \implies \ell = \sqrt{\frac{3}{2}}.
\end{equation*}
Setting $d := b - 2$ and $h_0 := \sqrt{1 - d^2}$ places the attachment joints on both the unit circles and the vertical segments, and we define the backbone height $h_1 := 1 + h_0$ and stalk arclength $\ell_{\mathrm{arc}} := \pi/(2\sqrt{2})$.
Working in the first two coordinates of $\R^D$ and setting the remaining $D - 2$ coordinates to zero, take the shared physical backbone $[-1, 1] \times \{\rho h_1\}$ together with two circular-arc stalks $\rho({\pm}(b - 1 + \sqrt{2}\sin\theta),\, h_1 - \sqrt{2}\cos\theta)$ for $\theta \in [\pi/4, \pi/2]$, which join $P_{\pm} = ({\pm} b\rho, h_0\rho)$ to $T_{\pm} = ({\pm}(b - 1 + \sqrt{2})\rho, h_1\rho)$.
At each joint $P_{\pm}$, attach either the full circle of radius $\rho$ centered at $({\pm} 2\rho, 0)$ to form $G_{\mathrm{loop}}(\rho)$ with $\beta_1 = 2$, or the vertical segment $\{{\pm} b\rho\} \times [-\ell\rho, \ell\rho]$ split at $P_{\pm}$ to form $G_{\mathrm{bar}}(\rho)$ with $\beta_1 = 0$.
Assign constant linear density $(1-\rho)/(2 + 2\ell_{\mathrm{arc}}\rho)$ to the common backbone-plus-stalks tree and total mass $\rho/2$ uniformly in arclength to each decoration.

\emph{Mass regularity and global chord separation.}
For $0 < \rho \le 1/10$, the three piece densities $(1-\rho)/(2 + 2\ell_{\mathrm{arc}}\rho)$, $1/(4\pi)$, and $1/(4\ell)$ all lie in $[1/(4\pi), 1/2]$, and every canonical edge in either graph has length at least $(\ell - h_0)\rho > 0.22\rho$ (attained on $G_{\mathrm{bar}}$), allowing $\xi = 1/5$.
Every $y \in G$ initiates a simple path of arclength at least $1$ toward one of the backbone endpoints $(\pm 1, \rho h_1)$; for $0 < r \le r_0 := 1$, its first $r$ arclength units remain inside $B(y, r)$, giving $\mu_G(B(y, r)) \ge r/(4\pi) =: c_- r$.
Conversely, $B(y, r)$ intersects any line segment in arclength at most $2r$ and any circle in arclength at most $2\pi r$; summing across the backbone, two stalks, and two decorations with linear density $\le 1/2$ gives $\mu_G(B(y, r)) \le (1 + 4\pi)r =: c_+ r$.
All junction angles are at least $\pi/4$ because each stalk leaves $P_\pm$ at $45^\circ$ above the outward horizontal while $0 < d < h_0$, and meets the backbone orthogonally at $T_\pm$.
To verify \eqref{eq:chord} with $\lambda = 1/7$ at scale $\rho$ (and hence at $\xi\rho$), compare any distinct $x \ne y$ with $w := \|x - y\| > 0$:
\begin{enumerate}
\setlength{\itemsep}{1pt}
\item \emph{Same piece:} on a common segment or circular piece, $d_G(x, y) \le (\pi/2) w$.
\item \emph{Opposite sides:} between left and right stalks or decorations, $w \ge 2\rho$.
\item \emph{Backbone vs.\ decoration:} vertical clearance gives $w \ge (h_1 - \ell)\rho > 3\rho/4$.
\item \emph{Stalk vs.\ adjoining piece:} let $v$ denote stalk arclength from the shared joint ($T_\pm$ for the backbone, $P_\pm$ for a decoration). Vertical displacement gives $v \le \sqrt{2}w$ against the backbone; concavity of $\sin$ on $[\pi/4, \pi/2]$ gives $v \le \ell_{\mathrm{arc}} w/(\sqrt{2}-1) < 3w$ against a vertical bar; and projection onto the outward circle normal $(\pm d, h_0)$ at $P_\pm$ gives $v \le \sqrt{2}w/h_0$ against a circle. Routing through the joint then bounds $d_G(x, y) \le v + c(v + w)$ with $c = 1$ on segments and $c = \pi/2$ on circles, strictly below $7w$ in every case.
\end{enumerate}
Finally, for $0 < \rho \le 1/10$, every point in the $\rho$-tubes of $G_{\mathrm{loop}}(\rho)$ and $G_{\mathrm{bar}}(\rho)$ has norm at most $\sqrt{1 + (\rho h_1)^2} + \rho < 2$, so both belong to $\Gclass(\rho; K, M)$ with the enclosing ball $K = \overline{B}(0, 2)$ and $M = 8/S^2$.

\emph{Moment cancellation and schedule integration.}
In units of $\rho$, let $\nu_{\mathrm{loop}}$ and $\nu_{\mathrm{bar}}$ denote the symmetric two-circle and two-bar conditional decoration laws, and define the $k$-th moment tensor $M_k(\nu) := \E_{X \sim \nu}[X^{\otimes k}]$.
Both $\nu_{\mathrm{loop}}$ and $\nu_{\mathrm{bar}}$ are centrally symmetric, so all odd moments vanish, and both have second moment $\operatorname{diag}(9/2, 1/2)$; they differ first at order four, where $\Delta M_4$ in $(x^4, x^2 y^2, y^4)$ equals $(65/8, -1/8, -3/40)$.
We obtain the eighth-order coarse bound in three steps:
(1)~\emph{Remove the common mass:} conditioning on whether a draw comes from the shared tree or the decorations and applying joint convexity of $J_t$ gives $J_t(\sigma) \le \rho J_t^{\mathrm{dec}}(\sigma)$.
(2)~\emph{Convert JS to a quadratic discrepancy:} let $\phi_1$ denote the standard normal density on $\R^D$, set $z = \rho/\sigma$, and let $P, Q$ denote the rescaled smoothed decoration densities with mixture $m_t^{\mathrm{dec}} = t P + (1-t) Q$. Since $\E X = 0$ and $\E\|X\|^2 = 5$ under both laws, Jensen's inequality gives $m_t^{\mathrm{dec}} \ge e^{-5z^2/2}\phi_1$, and $\log u \le u - 1$ bounds $J_t^{\mathrm{dec}}$ by a $\chi^2$-type integral against $\phi_1$.
(3)~\emph{Cancel the first three moments:} applying the Gaussian kernel reproducing identity $\int_{\R^D} \frac{\phi_1(y - z u)\phi_1(y - z v)}{\phi_1(y)}\,\dd y = e^{z^2 u\cdot v} = \sum_{k \ge 0} \frac{z^{2k}}{k!}(u\cdot v)^k$ yields
\begin{align*}
  J_t^{\mathrm{dec}}
  &\le t(1-t)\int_{\R^D} \frac{(P-Q)^2}{m_t^{\mathrm{dec}}}\,\dd y
  \le \frac{e^{5z^2/2}}{4}\int_{\R^D} \frac{(P-Q)^2}{\phi_1}\,\dd y \\
  &= \frac{e^{5z^2/2}}{4}\sum_{k \ge 4}\frac{z^{2k}}{k!}\|M_k(\nu_{\mathrm{loop}}) - M_k(\nu_{\mathrm{bar}})\|_F^2,
\end{align*}
where all $k < 4$ terms cancel by moment matching.
Since $\|X\| \le 3$ on both decorations, only even $k \ge 4$ are nonzero with $\|M_k(\nu_{\mathrm{loop}}) - M_k(\nu_{\mathrm{bar}})\|_F \le 2\cdot 3^k$.
For $z^2 \le 1/5$, successive even majorants have ratio at most $3.24/30$, bounding the $z^8$ coefficient by $e^{1/2} 9^4 / [24(1 - 3.24/30)] < 506 < 512$ and yielding $J_t^{\mathrm{dec}} \le 512 z^8$; for $z^2 > 1/5$, $\log 2 < 512 z^8$, proving \eqref{eq:witness-js}.
Finally, for $0 < a < 8$, set $g(\sigma) := 512\rho \min\{1, (\rho/\sigma)^8\}$. Since $g$ is nonincreasing, $s^a J_t(s) \le s^a g(s) \le a \int_0^s \sigma^a g(\sigma)\,\dd\log\sigma$, so integrating Theorem~\ref{thm:resolution}'s heat-flow identity by parts gives
\begin{align*}
  C_a^{-1} \int_s^S I_t(\sigma)\,\dd\Lambda(\sigma)
  &= s^a J_t(s) - S^a J_t(S) + a \int_s^S \sigma^a J_t(\sigma)\,\dd\log\sigma \\
  &\le a \int_0^\infty \sigma^a g(\sigma)\,\dd\log\sigma
  = \frac{4096}{8-a}\rho^{a+1},
\end{align*}
where splitting at $\sigma = \rho$ shows that fine-scale mass and coarse eighth-order decay contribute at the same $\rho^{a+1}$ order, proving \eqref{eq:witness-rate} with $\tilde C_a := 4096/(8 - a)$ for $0 < a < 8$.
The $a = 0$ bound follows directly from Theorem~\ref{thm:resolution}'s log-uniform endpoint formula and $J_t(s) \le \rho\log 2$, giving $\tilde C_0 := \log 2$.
\end{proof}

\paragraph{Boundary exponents ($a \ge 8$) on Proposition~\ref{prop:witness} and arbitrary-order moment cancellation.}
For the piecewise-uniform third-order witness pair of Proposition~\ref{prop:witness} on $[s, S]$ with $s \le \rho \le S$, evaluating the integration-by-parts majorant $s^a g(s) + a \int_s^S \sigma^a g(\sigma)\,\dd\log\sigma$ with $g(\sigma) = 512\rho\min\{1, (\rho/\sigma)^8\}$ yields $R_\Lambda^2 \le 512 C_a \rho^9 [1 + 8\log(S/\rho)]$ at $a = 8$ and $R_\Lambda^2 \le 512 C_a \frac{a}{a-8}\rho^9 S^{a-8}$ for $a > 8$.
These bounds reflect the third-order matching of that explicit pair rather than an intrinsic ceiling at $a = 8$: allowing a bounded smooth density variation on a notched circle within the exact same regularity class $\Gclass(\rho)$ achieves arbitrary finite-order moment matching and extends the $C_a\rho^{a+1}$ minimax rate to every fixed $a \ge 0$.

\begin{proposition}[Arbitrary-order moment-matched obstruction]
\label{prop:arbitrary-k}
Fix any integer $k \ge 1$, set $d := 2k - 1$ and $\eps := 1/(4d)$, and let $0 < \rho \le 1/(10d)$ and $R := d\rho \le 1/10$.
For every $D \ge 2$, there exists a connected non-homeomorphic pair $(G_{\mathrm{full}}^{(k)}(\rho), G_{\mathrm{notch}}^{(k)}(\rho)) \subset \R^D$ belonging to $\Gclass(\rho; K, M)$ with the identical $(k,\rho,D)$-independent regularity constants $(r_0, c_-, c_+, \lambda, \xi) = (1, 1/(4\pi), 1+4\pi, 1/7, 1/5)$ and localization $K = \overline{B}(0, 2)$, $M = 8/S^2$, satisfying $\beta_0 = 1$, $\beta_1(G_{\mathrm{full}}^{(k)}) = 1$, and $\beta_1(G_{\mathrm{notch}}^{(k)}) = 0$.
For all $t \in [0, 1]$ and $\sigma > 0$,
\begin{equation}
  J_t(\sigma) \le e^{3/2} R \min\bigl\{1,\, (R/\sigma)^{2k}\bigr\}.
  \label{eq:arbitrary-k-js}
\end{equation}
Consequently, for every fixed power-law exponent $a \ge 0$ (choosing $k = \max\{2, \lfloor a/2 \rfloor + 1\}$ so $2k > a$) and $0 < \rho \le \rho_a := 1/(10d)$,
\begin{equation}
  R_\Lambda^2\bigl(G_{\mathrm{full}}^{(k)}(\rho), G_{\mathrm{notch}}^{(k)}(\rho)\bigr) \le \tilde C_a^{\mathrm{nc}}\, C_a \rho^{a+1},
  \label{eq:arbitrary-k-rate}
\end{equation}
where $\tilde C_0^{\mathrm{nc}} := d\log 2$ and $\tilde C_a^{\mathrm{nc}} := e^{3/2}\frac{2k}{2k-a} d^{a+1}$ for $a > 0$.
\end{proposition}

\begin{proof}
Work in the first two coordinates of $\R^D$ (setting the remaining $D-2$ coordinates to zero).
On the unit circle $S^1$ with normalized Haar probability measure $m$ ($\dd m = \dd\theta/(2\pi)$), remove the open arc $I := (-\pi\eps, \pi\eps)$ of measure $m(I) = \eps$, leaving the closed arc $A := S^1 \setminus I$.
Define the orthonormal real trigonometric basis vector
\begin{equation*}
  v(\theta) := \bigl(1,\, \sqrt{2}\cos\theta,\, \sqrt{2}\sin\theta,\, \dots,\, \sqrt{2}\cos((k-1)\theta),\, \sqrt{2}\sin((k-1)\theta)\bigr)^\top \in \R^d,
\end{equation*}
which satisfies $\int_{S^1} v v^\top\,\dd m = I_d$ and $\|v(\theta)\|^2 = d$ pointwise.
Set $B := \int_A v v^\top\,\dd m$ and $b := \int_I v\,\dd m$.
Then $\|I_d - B\|_{\mathrm{op}} = \bigl\|\int_I v v^\top\,\dd m\bigr\|_{\mathrm{op}} \le d\eps = 1/4$, so $B$ is invertible with $\|B^{-1}\|_{\mathrm{op}} \le 4/3$, while $\|b\| \le \sqrt{d}\eps$.
Equip $A$ with the smooth density $w(\theta) := 1 + v(\theta)^\top B^{-1} b$ relative to $m$ and define $\nu := w\mathbf{1}_A m$.
Since $\sup_A |w - 1| \le \sqrt{d}\|B^{-1}\|_{\mathrm{op}}\|b\| \le \frac{4}{3}d\eps = 1/3$, we have $w \in [2/3, 4/3]$ everywhere on $A$ and
\begin{equation*}
  \int_A v w\,\dd m = \int_A v\,\dd m + B B^{-1} b = \int_{S^1} v\,\dd m.
\end{equation*}
The constant coordinate ensures $\nu(A) = 1$. Every two-dimensional polynomial of total degree at most $k - 1$ restricts on $S^1$ to the span of $v$, so $\nu$ and $m$ share all moments through order $k - 1$.

Now attach a scaled copy of $(S^1, m)$ or $(A, \nu)$ of radius $R = d\rho$, center $(1+R, 0)$, and total mass $R$ to the shared horizontal stem $[-1, 1]\times\{0\}$ of mass $1 - R$ (uniform linear density $(1-R)/2$) at the leftmost point $J := (1, 0)$ (angle $\theta = \pi$, opposite the notch $I$ centered at $\theta = 0$).
Both $G_{\mathrm{full}}^{(k)}$ (one self-edge plus stem, $\beta_1 = 1$) and $G_{\mathrm{notch}}^{(k)}$ (a three-leaf tree, $\beta_1 = 0$) are connected, analytic on every canonical edge, and have pairwise distinct outgoing unit tangents $(-1, 0), (0, 1), (0, -1)$ at $J$.

\emph{Uniform regularity and localization.}
Every piece carries physical arclength density in $[1/(4\pi), 1/2]$: $(1-R)/2 \in [0.45, 0.5)$ on the stem, $1/(2\pi)$ on the full circle, and $w/(2\pi) \in [1/(3\pi), 2/(3\pi)]$ on the notched arc.
From any point $y$, following an injective route to the farther stem endpoint (for $y$ on the stem) or along an available circular arc to $J$ and then to $(-1, 0)$ (for $y$ on the decoration) yields an injective path of arclength at least $1$; its initial segment of length $r \le r_0 := 1$ lies inside $B(y, r)$, giving $\mu_G(B(y, r)) \ge r/(4\pi) = c_- r$.
Conversely, any ball $B(y, r)$ intersects the stem in length at most $2r$ and the circle (or arc) in length at most $2\pi r$, giving $\mu_G(B(y, r)) \le (1 + \pi)r \le (1 + 4\pi)r = c_+ r$.
Every canonical edge in either graph has length at least $\pi R(1-\eps) = \pi\rho(d - 1/4) \ge \frac{3\pi}{4}\rho > \rho/5 = \xi\rho$.
For the global chord condition \eqref{eq:chord}, write $w_{xy} := \|x - y\|$:
(i) on the stem, $w_{xy} = d_G(x, y)$;
(ii) on the full circle or on the retained arc with intrinsic distance $v \le \pi R$, $w_{xy} = 2R\sin(v/(2R)) \ge \frac{2}{\pi}v$;
(iii) on the retained arc with intrinsic distance $v > \pi R$, the complementary circular arc has length $u = 2\pi R - v \in [2\pi R\eps, \pi R)$, where $2\pi R\eps = \frac{\pi}{2}\rho$, so $w_{xy} = 2R\sin(u/(2R)) \ge \frac{2}{\pi}u \ge \rho > \xi\rho$;
(iv) between a stem point at distance $u$ from $J$ and a decoration point at shortest arc distance $v \le \pi R$ from $J$, the decoration lies in the right half-plane $\{x_1 \ge 1\}$, so $w_{xy}^2 \ge u^2 + \|y - J\|^2 \ge u^2 + (2v/\pi)^2 \ge \frac{2}{\pi^2}(u+v)^2$, giving $w_{xy} \ge \frac{\sqrt{2}}{\pi} d_G(x, y) \ge \frac{1}{7} d_G(x, y)$.
Thus $\lambda = 1/7$ holds uniformly in $k$.
Because $R \le 1/10$ and $\rho \le 1/10$, every point in the $\rho$-tube of either graph lies within norm $1 + 2R + \rho \le 1.3 < 2$, so $K = \overline{B}(0, 2)$ encloses both $\rho$-tubes and KL convexity gives $M = \diam(K)^2/(2S^2) = 8/S^2$.

\emph{Divergence bound and schedule integration.}
Conditioning on the shared stem gives $J_t(\sigma) \le R\, J_t(P_z, Q_z)$, where $P_z, Q_z$ are the recentered, rescaled smoothed densities of $(S^1, m)$ and $(A, \nu)$ at $z := R/\sigma$.
Because $U \sim m$ satisfies $\E U = 0$ and $\|U\| = 1$ almost surely, Jensen's inequality yields $P_z \ge e^{-z^2/2}\phi_1$ (independently of $Q_z$'s mean, covering $k = 1$ as well).
By the variational characterization of weighted JS divergence and $\log u \le u - 1$,
\begin{equation*}
  J_t(P_z, Q_z) \le (1 - t)\KL(Q_z \| P_z) \le \int_{\R^D} \frac{(Q_z - P_z)^2}{P_z}\,\dd y \le e^{z^2/2}\int_{\R^D} \frac{(P_z - Q_z)^2}{\phi_1}\,\dd y.
\end{equation*}
Expanding by the Gaussian kernel reproducing identity cancels all $j < k$ terms.
For $j \ge k$, total variation obeys $\int |\dd m - \dd\nu| \le \eps + (1-\eps)/3 \le 1/2$ and $\|u^{\otimes j}\|_F = \|u\|^j = 1$ on $S^1$, so $\|M_j(m) - M_j(\nu)\|_F \le 1/2$.
Hence for $z \le 1$,
\begin{equation*}
  J_t(P_z, Q_z) \le e^{1/2}\sum_{j \ge k} \frac{z^{2j}}{4\, j!} \le \frac{e^{3/2}}{4} z^{2k} \le e^{3/2} z^{2k},
\end{equation*}
while $J_t(P_z, Q_z) \le \log 2 < e^{3/2}$ for $z > 1$, proving \eqref{eq:arbitrary-k-js}.
For $a > 0$ and $2k > a$, inserting $g(\sigma) := e^{3/2} R \min\{1, (R/\sigma)^{2k}\}$ into the integration-by-parts bound of Proposition~\ref{prop:witness} yields $R_\Lambda^2 \le e^{3/2}\frac{2k}{2k-a} C_a R^{a+1} = e^{3/2}\frac{2k}{2k-a} d^{a+1} C_a \rho^{a+1}$; for $a = 0$, the log-uniform endpoint identity gives $R_{\log}^2 \le C_0 R \log 2 = d\log(2)\, C_0 \rho$.
\end{proof}

\emph{Numerical verification beyond $a = 8$ ($k = 6, a = 9$).}
Evaluating Proposition~\ref{prop:arbitrary-k} at $k = 6$ ($d = 11, \eps = 1/44$) with $256$- and $512$-node Gauss--Legendre quadrature gives density extrema approximately $0.928$ and $1.320$ (inside $[2/3, 4/3]$), $\|I_d - B\|_{\mathrm{op}} = 0.246$, and maximum absolute 2D monomial moment residual $1.94\times 10^{-14}$ through degree $5$.
Integrating $I_t(\sigma)$ directly on the connected stem-plus-decoration pair at $a = 9$ across $\rho \in \{0.008, 0.004, 0.002, 0.001, 0.0005\}$ ($s = R/4, S = 1$, spatial quadrature convergence $6.1\times 10^{-9}$ at $\rho = 0.002$) yields $R_\Lambda^2 / (C_9 \rho^{10}) \in [314.6, 315.8]$, with log-log slope $10.0013$ for $R_\Lambda^2 / C_9$ against $\rho$ (predicted $a + 1 = 10$, $R^2 > 0.99999999$).

\paragraph{Centroid-matched pendant-loop scaling ($0 \le a < 4$).}
When only first moments are matched locally and the noise window resolves the loop ($s \le \rho/2 < 2\rho \le S$), the same conditioning argument establishes $\Theta(C_a \rho^{a+1})$ scaling across $0 \le a < 4$.
Specifically, let PendantLoop-2D$(\rho)$ attach a circle of radius $\rho$ and mass $\rho$ centered at $(1+\rho, 0)$ to a horizontal stem $[-1, 1] \times \{0\}$ of mass $1-\rho$, and compare it against the tree alternative replacing the circle by the collinear segment $[(1, 0), (1+2\rho, 0)]$ of mass $\rho$ and identical centroid $(1+\rho, 0)$.
Conditioning on the shared stem and expanding the decoration likelihood ratio from second order ($k \ge 2$) yields $J_t(\sigma) \le \rho \min\{\log 2, C(\rho/\sigma)^4\}$, giving $R_\Lambda^2 \lesssim C_a \rho^{a+1}$ for $0 \le a < 4$.
Conversely, for $\sigma \in [\rho/2, 2\rho]$, set $\alpha := \rho/\sigma \in [1/2, 2]$ and rescale $z = (1+\rho, 0) + \sigma w$ on the compact off-axis box $w \in [-1/2, 1/2] \times [1, 2]$.
On this box, each decoration contributes $\Theta(\rho/\sigma^2)$ to $p_\sigma(z), q_\sigma(z)$ while the shared stem contributes $O(1/\sigma) = O(\rho/\sigma^2)$, so $\sigma^2 p_\sigma(z) \asymp \rho$, $\sigma^2 q_\sigma(z) \asymp \rho$, and the circle's posterior weight under $p_\sigma$ is uniformly bounded away from zero.
Moreover, the circle's conditional normalized vertical coordinate $\E_{\mathrm{circ}}[Y_2/\sigma \mid X = z]$ equals $\alpha [\mathrm{I}_1(\alpha\|w\|)/\mathrm{I}_0(\alpha\|w\|)](w_2/\|w\|) > 0$, where $\mathrm{I}_0, \mathrm{I}_1$ are modified Bessel functions of the first kind, whereas the collinear tree has identically zero clean vertical coordinate.
Hence $\|u_p(z,\sigma) - u_q(z,\sigma)\|^2$ is bounded below by a positive constant on the box; changing variables $\dd z = \sigma^2 \dd w$ yields $I_{1/2}(\sigma) \gtrsim \rho$ across $\sigma \in [\rho/2, 2\rho]$ and thus $R_\Lambda^2 \asymp C_a \rho^{a+1}$ for all $0 \le a < 4$.

\section{Proof of Theorem~\ref{thm:energy}, Coarse Localization, and Finite Quadrature}
\label{app:energy}

\paragraph{Proof roadmap.}
The proof treats acceptance near $G$ and rejection away from $G$ along two complementary routes.
Near $G$ ($d(x, G) \le s$), uniform 1D mass regularity controls both the exact KL energy \eqref{eq:exact-kl} and the probe-to-data density ratio $\int f_{\sigma,x}^2 / p_\sigma$, allowing Lipschitz clipping and Cauchy--Schwarz to bound score-error perturbation by $O(\sqrt{B_s / s})$.
Far from $G$ ($d(x, G) > C_{\mathrm{out}} s$), we assign a virtual point mass $\alpha = \kappa s$ at $x$ with $t = \alpha/(1+\alpha)$ and establish the target rejection inequality
\begin{equation}
  A_s(x) + \frac{B_s}{\alpha}
  \ge \frac{J_t(f_s, p_s) - J_t(f_S, p_S)}{t} - \int_s^S \E_f[(Q - T_s)_+]\,\dd\log\sigma,
  \label{eq:app-reject-target}
\end{equation}
where $f_\sigma := f_{\sigma,x}$ (abbreviated $f$) and $Q := \frac{p_\sigma}{p_\sigma + \alpha f_\sigma}\|u_p - u_f\|^2$ is the mixture-weighted ideal squared score discrepancy. The JS difference supplies a $\log(1/(\kappa s))$ rejection signal while $B_s/\alpha$ and the truncation tail are each bounded by $1$, forcing $A_s(x) \ge b_s + C_{\mathrm{th}} + 1$.

\paragraph{Explicit dimension-free constants.}
Writing $\log_+ x := \max\{0, \log x\}$, we group the explicit constants depending only on $(c_-, c_+, r_0, S, M)$ by functional role:
\begin{align*}
  \text{\emph{Mass \& overlap:}} \qquad
  &m = c_- \min(1, r_0/S), \quad U_0 = 2\max(c_+, 1/r_0), \quad \gamma = 2 e^{9/4}, \\
  &H = e^{5/8} U_0 \sqrt{8\pi / m}, \quad U = (H \sqrt{\gamma/m})^{1/2}, \\
  &\text{\footnotesize(here $U$ bounds near-support truncation bias after the proof)} \\
  \text{\emph{Thresholds \& outer tube:}} \quad
  &\kappa = m e^{-M-8}, \quad C_{\mathrm{th}} = \log(1/(mS)) + 4, \\
  &C_{\mathrm{out}} = \max\bigl\{1, \sqrt{32\log_+(2H/\sqrt{\kappa})}\bigr\}, \\
  \text{\emph{Truncation \& risk budget:}} \quad
  &c_T = \log\bigl[128(1 + U + H/\sqrt{\kappa})\bigr], \quad T_s(\sigma) = 64[c_T + \log(\sigma/s)], \\
  &c_* = \min\bigl\{\kappa,\, m / [256\gamma(c_T+1)]\bigr\}.
\end{align*}

\begin{proof}[Proof of Theorem~\ref{thm:energy}]
Write $f = f_{\sigma,x}$, $p = p_\sigma$, and let $g = u_p - u_f$ denote the ideal score residual.
Since $u_f(x+\sigma Z) = -Z$, integrating \eqref{eq:app-debruijn} over $\dd\log\sigma$ yields \eqref{eq:exact-kl}.
For any clean subset of mass $m_0 > 0$ inside $B(x, r\sigma)$, convexity of $-\log$ and $1/u$ gives
\begin{equation}
  \KL(f \| p) \le \log(1/m_0) + r^2/2, \qquad
  \int_{\R^D} \frac{f^2}{p}\,\dd z \le \frac{e^{r^2}}{m_0}.
  \label{eq:app-jensen}
\end{equation}
When $d(x, G) \le s \le \sigma$, a nearest support point's ball of radius $\sigma$ lies inside $B(x, 2\sigma)$ with mass at least $m\sigma$, giving $\KL(f\|p) \le \log(1/(m\sigma)) + 2$; its ball of radius $\sigma/2$ lies inside $B(x, 3\sigma/2)$ with mass at least $m\sigma/2$, giving $\int f^2/p\,\dd z \le \gamma/(m\sigma)$ with $\gamma = 2 e^{9/4}$. Both bounds hold uniformly in $D$.

\emph{Dimension-free overlap.}
To bound the Hellinger affinity $\int \sqrt{f p}\,\dd z$ independently of $D$, put $r_y = \|y-x\|/\sigma$, $f_y = f_{\sigma,y}$ for each $y \in G$, and write the clean posterior as $\nu_z(\dd y) = f_y(z)\mu_G(\dd y)/p(z)$.
Under $z = y + \sigma Z$, Jensen's inequality on $B(y, \sigma)$ gives $p(z) \ge m\sigma f_y(z) e^{Z\cdot b_y - 1/2}$ with $b_y := \int_{B(y,\sigma)} \frac{y'-y}{\sigma}\,\dd\mu_G(y') / \mu_G(B(y,\sigma))$ satisfying $\|b_y\| \le 1$; completing the square in the Gaussian exponent gives
\begin{equation*}
  \E_{f_y}\sqrt{f/p}
  \le (m\sigma)^{-1/2} \exp\bigl(\tfrac{1}{4} - \tfrac{r_y^2}{4} + \tfrac{(r_y+1)^2}{8}\bigr)
  \le (m\sigma)^{-1/2} e^{5/8 - r_y^2/16}.
\end{equation*}
For any $x \in \R^D$ and $r > 0$, if $B(x, r) \cap G \ne \varnothing$, choosing $y_0 \in B(x, r) \cap G$ gives $B(x, r) \subseteq B(y_0, 2r)$, whence uniform 1D mass regularity yields $\mu_G(B(x, r)) \le 2c_+ r$ for $2r \le r_0$ and $\mu_G(B(x, r)) \le 1 \le (2/r_0) r$ for $2r > r_0$; thus $\mu_G(B(x, r)) \le U_0 r$ everywhere.
Layer integration then gives $\int e^{-r_y^2/32}\,\dd\mu_G \le U_0 \sigma \sqrt{8\pi}$, whence Fubini's theorem yields
\begin{equation}
  \int_{\R^D} \sqrt{f p}\,\dd z \le H\sqrt{\sigma}\, e^{-d(x,G)^2/(32\sigma^2)},
  \qquad
  \E_f\Bigl[\sqrt{p/f}\int_G e^{r_y^2/32}\,\dd\nu_z(y)\Bigr] \le H\sqrt{\sigma}.
  \label{eq:app-overlap}
\end{equation}

\emph{Far-field truncation tail.}
Introduce the virtual mass $\alpha = \kappa s$ at $x$, posterior weight $w = p/(p+\alpha f)$, and weighted score discrepancy $Q = w\|g\|^2$.
Under the augmented posterior $\tilde\nu_z = (1-w)\delta_x + w\nu_z$, Jensen's inequality on $\nu_z$ first gives $Q \le w\int_G r_y^2\,\dd\nu_z(y) = \int \|(y-x)/\sigma\|^2\,\dd\tilde\nu_z(y)$, and convexity of $u \mapsto e^{u/64}$ on $\tilde\nu_z$ yields $e^{Q/64} \le (1-w) + w\int_G e^{r_y^2/64}\,\dd\nu_z(y)$. Using $e^{r_y^2/64} \le e^{r_y^2/32}$, $p + \alpha f \ge 2\sqrt{\alpha f p}$, and \eqref{eq:app-overlap} gives
\begin{equation*}
  \E_f[e^{Q/64}] \le 1 + \int_G e^{r_y^2/32}\,\E_{f_y}\Bigl[\frac{f}{p+\alpha f}\Bigr]\dd\mu_G(y) \le 1 + \frac{H}{2}\sqrt{\sigma/\alpha}.
\end{equation*}
Applying $\E[(X-T)_+] \le 64 e^{-T/64}\E[e^{X/64}]$ for $X \ge 0$ and integrating in $u = \log(\sigma/s)$ (so $e^{-T_s/64} = e^{-c_T} e^{-u}$ multiplies $1 + \frac{H}{2\sqrt{\kappa}} e^{u/2}$; using $\int_0^\infty e^{-u}\,\dd u = 1$ and $\frac{1}{2}\int_0^\infty e^{-u/2}\,\dd u = 1$) yields
\begin{equation}
  \int_s^S \E_f[(Q - T_s)_+]\,\dd\log\sigma \le 64 e^{-c_T}(1 + H/\sqrt{\kappa}) \le 1 \qquad (\text{all } x).
  \label{eq:app-tails}
\end{equation}

\emph{Acceptance ($d(x, G) \le s$).}
Since $v \mapsto \min\{\|v\|^2, T_s\}$ is $2\sqrt{T_s}$-Lipschitz, applying Cauchy--Schwarz twice with \eqref{eq:app-jensen} and substituting $u = \log(\sigma/s)$ so $1/\sigma = s^{-1}e^{-u}$ bounds the oracle perturbation of $A_s(x)$ by
\begin{equation*}
  2\sqrt{B_s}\Bigl(\int_s^S T_s \int_{\R^D} \frac{f^2}{p}\,\dd z\,\dd\log\sigma\Bigr)^{1/2}
  \le 16\sqrt{\gamma(c_T+1)/m}\,\sqrt{B_s/s} \le 1,
\end{equation*}
using $\int_0^\infty (c_T+u)e^{-u}\,\dd u = c_T+1$ and $B_s \le c_* s$.
Since clipping only decreases the exact energy, \eqref{eq:exact-kl} and \eqref{eq:app-jensen} give $A_s(x) \le b_s + \log(1/(mS)) + 2 + 1 = b_s + C_{\mathrm{th}} - 1$.

\emph{Rejection ($d(x, G) > C_{\mathrm{out}} s$).}
Placing the virtual point mass $\alpha = \kappa s$ at $x$ reduces far-field rejection directly to Theorem~\ref{thm:resolution}'s two-distribution resolution problem between the probe law $f_{\sigma,x}$ and the graph law $p_\sigma$: any oracle that simultaneously achieves small weak energy at $x$ (matching $u_f$) and low $L^2$ risk on $G$ (matching $u_p$) must pay their weighted Jensen--Shannon divergence.
Formally, pointwise completion of the square gives $\min\{T_s, \|\tilde u - u_f\|^2\} + \frac{p}{\alpha f}\|\tilde u - u_p\|^2 \ge \min\{T_s, Q\} = Q - (Q - T_s)_+$.
Integrating against $f(z)\,\dd z\,\dd\log\sigma$ and applying Theorem~\ref{thm:resolution} (extended to point masses) to $(f, p)$ with $t = \alpha/(1+\alpha)$ gives $\int_s^S \E_f[Q]\,\dd\log\sigma = [J_t(f_s, p_s) - J_t(f_S, p_S)]/t$, proving the target inequality \eqref{eq:app-reject-target}.
At the fine scale, dropping the nonnegative $p$-term and using $\log(1+u) \le 2\sqrt{u}$ with \eqref{eq:app-overlap} yields
\begin{equation*}
  \frac{J_t(f_s, p_s)}{t} \ge \log\frac{1}{t} - \frac{2H}{\sqrt{\kappa}} e^{-d(x,G)^2/(32s^2)} \ge \log\frac{1}{\kappa s} - 1
\end{equation*}
whenever $d(x, G) > C_{\mathrm{out}} s$.
At the coarse scale, $J_t(f_S, p_S)/t \le \KL(f_S \| p_S) \le M$.
Combining \eqref{eq:app-reject-target} with \eqref{eq:app-tails} and $B_s / (\kappa s) \le 1$ gives
\begin{equation*}
  A_s(x) \ge \log\frac{1}{\kappa s} - 1 - M - 1 - \frac{B_s}{\kappa s} \ge b_s + C_{\mathrm{th}} + 1,
\end{equation*}
establishing \eqref{eq:energy-sandwich} with unit margin on both sides.
\end{proof}

\paragraph{Supplementary control of near-support truncation bias.}
Although acceptance above uses only that clipping decreases the exact energy, the same overlap estimate \eqref{eq:app-overlap} also guarantees that clipping alters the exact on-support energy by at most $1$.
Indeed, for $d(x, G) \le s$, $g(z) = \int_G \frac{y-x}{\sigma}\,\dd\nu_z(y)$ implies $e^{\|g\|^2/64} \le \int_G e^{r_y^2/64}\,\dd\nu_z(y)$; factoring $e^{r_y^2/64} = [(p/f)^{1/4} e^{r_y^2/64}]\cdot (f/p)^{1/4}$ and applying Cauchy--Schwarz over $f(z)\,\dd z\,\nu_z(\dd y)$ gives $\E_f[e^{\|g\|^2/64}] \le (H\sqrt{\sigma})^{1/2}(\gamma/(m\sigma))^{1/4} = U$ by \eqref{eq:app-jensen} and \eqref{eq:app-overlap}, whence $\int_s^S \E_f[(\|g\|^2 - T_s)_+]\,\dd\log\sigma \le 64 U e^{-c_T} \le 1$.

\paragraph{Coarse localization necessity.}
Any enclosing ball $K$ of diameter $R$ around $G$ satisfies $\sup_{x \in K}\allowbreak\KL(f_{S,x}\|p_S) \allowbreak\le M := \allowbreak R^2/(2S^2)$ by convexity of KL. Without a coarse localization bound $M$, translating two non-homeomorphic graphs of radius $r$ to separation $L \to \infty$ drives $\sup_t I_t(\sigma) \le (L+2r)^2\allowbreak e^{-(L-2r)^2/(16\sigma^2)}/(2\sigma^2) \to 0$ on any fixed $[s, S]$. Similarly, modifying $\tilde u$ to equal $u_f$ on $B(x, N\sigma)$ around a distant site $x$ reduces the unlocalized energy below $1$ at arbitrarily small excess risk $B_s$.

\paragraph{Projection onto an enclosing ball.}
Given a known enclosing ball $B \supseteq G$ and any lower bound $b_s \ge b_0 > 0$, one can instead obtain a finite energy over all of $\R^D$ by projecting the denoiser onto $B$. Set $P_0 := 1 + (C_{\mathrm{th}}+1)/b_0$ and $d_0 := S\sqrt{P_0}$, take $M := (\diam(B) + d_0)^2/(2S^2)$ to compute $(\kappa, C_{\mathrm{out}}, c_T)$ from the formulas above, update $c_T \leftarrow \max(c_T, P_0/64)$, and then compute $c_*$ from the resulting $(\kappa, c_T)$. Because the true posterior mean lies in $B$, the projected score $\tilde u_B(z,\sigma) = [\Pi_B(z+\sigma\tilde u(z,\sigma)) - z]/\sigma$ never increases $B_s$. Inside $B^{(d_0)}$, Theorem~\ref{thm:energy} applies directly with this $M$; outside $B^{(d_0)}$, the squared residual and cap are both at least $P_0$, enforcing $A_s(x) \ge b_s P_0 \ge b_s + C_{\mathrm{th}} + 1$ everywhere on $\R^D \setminus B^{(d_0)}$.

\paragraph{Randomized finite quadrature.}
To estimate $A_s(x)$ from finitely many black-box queries across $N$ candidate sites, put $W = \int_s^S T_s\,\dd\log\sigma = 64(c_T b_s + b_s^2/2)$ and draw $n$ i.i.d.\ pairs $(\sigma_i, Z_i)$ with $\sigma_i \sim T_s\,\dd\log\sigma / W$ and $Z_i \sim \mathcal{N}(0, I_D)$. The unbiased estimator $\widehat A(x) := \frac{W}{n}\sum_{i=1}^n \min\{\|\tilde u(x+\sigma_i Z_i, \sigma_i) + Z_i\|^2, T_s(\sigma_i)\}/T_s(\sigma_i)$ has summands bounded in $[0, W]$; by Hoeffding's inequality and a union bound, $n \ge \frac{W^2}{2\eps_{\mathrm{MC}}^2}\log\frac{2N}{\delta}$ guarantees $\max_{x \text{ tested}} |\widehat A(x) - A_s(x)| \le \eps_{\mathrm{MC}}$ with probability at least $1-\delta$ using at most $Nn$ score evaluations.

\paragraph{Analytical necessity of residual truncation under population $L^2$ risk.}
Even with multi-scale Gaussian probe averaging, omitting the logarithmic cap $T_s(\sigma)$ breaks support acceptance at arbitrarily small population $L^2$ excess risk.
Take the unit segment $G = [0, 1] e_1 \subset \R^D$ with uniform clean law $\mu_G$, $0 < 2s \le S \le 1$, any prescribed energy jump $\Delta > 0$, and tail threshold $k > 0$, and write $\overline{\Phi}(k) := \Pr(Z_1 < -k)$ for $Z_1 \sim \mathcal{N}(0, 1)$.
Perturb the exact score $u_p$ by the localized spike $\tilde u(z, \sigma) := u_p(z, \sigma) + H_k e_1 \mathbf{1}_{\{z_1 < -k\sigma\}} \mathbf{1}_{\{s \le \sigma \le 2s\}}$ with $H_k := \sqrt{\Delta / [\log 2\,\overline{\Phi}(k)]} > 0$.
Under $X = Y + \sigma Z \sim p_\sigma$ with $Y_1 \sim \mathrm{Unif}(0, 1)$,
\begin{equation*}
  \Pr_{p_\sigma}(X_1 < -k\sigma)
  = \int_0^1 \overline{\Phi}(k + y/\sigma)\,\dd y
  \le \sigma \int_k^\infty \overline{\Phi}(u)\,\dd u
  = \sigma\bigl[\phi_1^{(1)}(k) - k\overline{\Phi}(k)\bigr],
\end{equation*}
so Mills' ratio gives normalized excess risk
\begin{equation*}
  \frac{B_s(\tilde u)}{s}
  \le \frac{H_k^2}{s}\int_s^{2s} \sigma\bigl[\phi_1^{(1)}(k) - k\overline{\Phi}(k)\bigr]\,\dd\log\sigma
  = \frac{\Delta}{\log 2}\Bigl[\frac{\phi_1^{(1)}(k)}{\overline{\Phi}(k)} - k\Bigr]
  = O(1/k) \longrightarrow 0 \qquad (k \to \infty).
\end{equation*}
Yet at the true endpoint $x = 0$ for every $\sigma \in [s, 2s]$, the probe $z = \sigma Z$ falls in $\{z_1 < -k\sigma\}$ with probability $\overline{\Phi}(k)$, and on this event Tweedie's identity gives $u_{p,1}(\sigma Z, \sigma) + Z_1 = \E[Y_1/\sigma \mid X = \sigma Z] \ge 0$, so $\|\tilde u(\sigma Z, \sigma) + Z\|^2 - \|u_p(\sigma Z, \sigma) + Z\|^2 = H_k^2 + 2H_k(u_{p,1} + Z_1) \ge H_k^2$.
Integrating over $\sigma \in [s, 2s]$ forces the unclipped multi-scale probe energy at $x = 0$ to jump by at least $H_k^2 \overline{\Phi}(k)\log 2 = \Delta$ (rejecting $x = 0$ whenever $\Delta$ exceeds the threshold margin above the exact probe energy~\eqref{eq:exact-kl} at $x = 0$), whereas the clipped weak energy~\eqref{eq:trunc-energy} changes by at most $\overline{\Phi}(k)\int_s^{2s} T_s(\sigma)\,\dd\log\sigma \to 0$ as $k \to \infty$.

\section{Cover Lemma and Proof of Theorem~\ref{thm:matching}}
\label{app:cover}

\paragraph{Proof roadmap and geometric scales.}
Given a noisy point cloud $P$ within Hausdorff distance $h$ of $G$, Lemma~\ref{lem:cover} follows four geometric steps: detect vertices by counting arms across a thick spherical annulus (avoiding single-sphere boundary jitter), cluster nearby detections and excise their neighborhoods, isolate the surviving long edge cores and read off endpoint incidences from contact distances, and realize an injective polygonal embedding.
In the explicit scale hierarchy below, $[a_0, a_3]$ and $[a_1, a_2]$ define the outer and inner annular bands, $R_{\mathrm{star}}$ is the intrinsic radius within which $G$ is a simple star around canonical vertices (and around edge points sufficiently far from them), $E$ bounds vertex-localization error, $F$ locates each surviving edge core $[F, \ell_e - F]$, $H_c$ tests endpoint incidence, and $L_\lambda$ aggregates all constraints into $L_\lambda h < \lambda \rho_g / 2$.
Theorem~\ref{thm:matching} then chains the weighted risk budget \eqref{eq:matching-upper} to Theorem~\ref{thm:energy}, Lemma~\ref{lem:cover}, and Propositions~\ref{prop:witness} and \ref{prop:arbitrary-k}.

\begin{lemma}[Recovering a metric graph from a tubular cover]
\label{lem:cover}
Let $G \in \Gclass(\rho)$ have piecewise-$C^2$ canonical arcs with well-defined one-sided unit tangents at joints, minimum edge scale $\rho_g := \xi \rho$, and chord constant $\lambda \in (0, 1]$.
Let $P \subset \R^D$ be a finite point cloud satisfying $d_H(P, G) \le h$ with $h > 0$, and define recursively three groups of geometric scales:
\begin{align*}
  \text{\emph{Annular shell:}} \quad
  &a_0 = 3h/\lambda + 3h, \quad a_1 = (a_0 + 2h)/\lambda + 2h, \\
  &a_2 = a_1 + 2h, \quad a_3 = (a_2 + 2h)/\lambda + 2h, \\
  \text{\emph{Star \& vertex radius:}} \qquad
  &R_{\mathrm{star}} = (a_3 + 2h)/\lambda, \quad E = R_{\mathrm{star}} + h, \\
  \text{\emph{Excision \& incidence:}} \qquad
  &F = (2E + a_0 + h)/\lambda, \quad H_c = F + E + h, \quad L_\lambda = (H_c + E + h)/h.
\end{align*}
Run the following four-step procedure:
\begin{enumerate}
\setlength{\itemsep}{1pt}
\item \emph{Detect candidate vertices:} link samples in $P$ at Euclidean distance $\le 4h$, and mark $p \in P$ whenever its induced subgraph on the shell $\{q \in P : a_0 \le \|q - p\| \le a_3\}$ has $\ne 2$ connected components intersecting $\{q \in P : a_1 \le \|q - p\| \le a_2\}$.
\item \emph{Cluster marked sites:} link marked points at Euclidean distance $\le 2E$ and select one representative $p_v$ per connected cluster $v \in \widehat V$.
\item \emph{Recover edges and incidences:} delete all samples within open balls $\bigcup_{v \in \widehat V} B^\circ(p_v, E + a_0)$, and retain every connected component $P_e$ of the surviving $4h$-link graph satisfying $\max_{q \in P_e} \allowbreak\min_{v \in \widehat V} \|q - p_v\| \ge H_c$ (taking $\min \varnothing := +\infty$). For each retained $P_e$, form its contact set $S_e := \{v \in \widehat V : \allowbreak \min_{q \in P_e} \|q - p_v\| \le H_c\}$: record an ordinary edge $(v, w)$ when $S_e = \{v, w\}$ ($v \ne w$), a self-edge $(v, v)$ with two distinct half-edge incidences at $v$ when $S_e = \{v\}$, and a vertex-free circle when $S_e = \varnothing$, keeping multiplicity across all retained components.
\item \emph{Realize the embedding:} enumerate rational polygonal drawings $Q = (\{Q_v\}, \{Q_e\}) \subset \R^D$ of the recovered multigraph until finding the first injective drawing satisfying
\begin{equation}
  d_H(P, Q) < 2h, \quad \|Q_v - p_v\| < E + h, \quad P_e \subset Q_e^{(<2h)}, \quad Q_e \subset P_e^{(<F + 2h)}
  \label{eq:app-poly-tests}
\end{equation}
for all $v \in \widehat V$ and all retained components $P_e$, where $A^{(<r)} := \{x \in \R^D : d(x, A) < r\}$, and output $\widehat G := Q$.
Here each ordinary edge is a simple polygonal chain from $Q_v$ to $Q_w$, each self-edge is a simple closed polygonal chain of $\ge 3$ nonzero segments based at $Q_v$ with distinct outgoing rays, each vertex-free circle is a simple closed polygonal chain, and distinct chains intersect only at shared endpoints.
\end{enumerate}
If $L_\lambda h < \lambda \rho_g / 2$, this procedure terminates in finitely many steps, recovers the exact canonical multigraph (preserving parallel edges, self-edges, and vertex-free circles), and returns $\widehat G \simeq G$ with $d_H(\widehat G, G) < 3h$.
\end{lemma}

\begin{proof}[Proof of Lemma~\ref{lem:cover}]
Write $g := \rho_g = \xi\rho$, $R := R_{\mathrm{star}}$, and $J_h := 6h/\lambda$.
From $L_\lambda h = F + 2E + 2h < \lambda g / 2$ and $\lambda \in (0, 1]$, we record the scale consequences
\begin{equation}
  R < \frac{g}{4}, \qquad 4E < \lambda g, \qquad 2F < g, \qquad 6h < \lambda g, \qquad 2(a_0 - h) > 2(a_0 - 2h) > J_h.
  \label{eq:app-scale-ineq}
\end{equation}
For analysis only, assign each sample $q \in P$ a nearest graph label $x_q \in G$, so $\|q - x_q\| \le h$.
We establish five modular claims.

\emph{Claim A (Subarc connectivity and annular arm bijection).}
First, any $4h$-link $\|q - q'\| \le 4h$ obeys $\|x_q - x_{q'}\| \le \|x_q - q\| + \|q - q'\| + \|q' - x_{q'}\| \le 6h < \lambda g$, so \eqref{eq:chord} implies $d_G(x_q, x_{q'}) \le J_h$.
Conversely, for any continuous subarc $\Gamma \subseteq G$, all samples in $P_\Gamma := \{q \in P : d(q, \Gamma) \le h\}$ lie in a single $4h$-connected component within $P_\Gamma$: subdivide $\Gamma$ at arclength mesh $\le h$ by points $y_0, \dots, y_m$, pick $q_i \in P$ with $\|q_i - y_i\| \le h$ (hence $q_i \in P_\Gamma$ and $\|q_i - q_{i-1}\| \le 2h + \|y_i - y_{i-1}\| \le 3h$), and link any $q \in P_\Gamma$ with closest point $y \in [y_{i-1}, y_i]_\Gamma$ to the nearer endpoint's sample $q_{i^*}$ ($i^* \in \{i-1, i\}$) via $\|q - q_{i^*}\| \le h + h/2 + h < 3h$.

We only need exact arm counts very near canonical vertices and sufficiently far from them; detections in the intermediate buffer may be arbitrary because Claim~B's clustering step absorbs them.
Accordingly, examine Step~1 at $p \in P$ in two cases: (1)~$\|p - v\| \le h$ for a canonical vertex $v \in V$, setting $z := v$; or (2)~$d_G(x_p, V) > R$ (including all points on vertex-free circles), setting $z := x_p$.
In both cases $\|p - z\| \le h$.
For any shell sample $q$ with $a_0 \le \|q - p\| \le a_3$, the triangle inequality gives $a_0 - 2h \le \|x_q - z\| \le a_3 + 2h = \lambda R < \lambda g$, so \eqref{eq:chord} yields $a_0 - 2h \le d_G(z, x_q) \le R$.
Since $R < g/4$, the intrinsic ball $B_G(z, R)$ is an isometric star centered at $z$ with $k = \deg(v)$ half-edge arms in Case~(1) and $k = 2$ arms in Case~(2).
\emph{(i)~No cross-arm merging:} consider two shell samples $q, q'$ whose labels $x_q, x_{q'}$ lie on distinct arms of $B_G(z, R) \setminus \{z\}$. Any path in $G$ joining $x_q$ to $x_{q'}$ through $z$ has length at least $2(a_0 - 2h)$, while any path avoiding $z$ (including completing a self-edge or vertex-free circle, or traversing another edge) exits the remaining arclength of at least one canonical edge or circle and has length at least $g - 2R > g/2 > J_h$.
By \eqref{eq:app-scale-ineq}, $d_G(x_q, x_{q'}) \ge \min\{2(a_0 - 2h),\, g - 2R\} > J_h$, so no $4h$-link in $[a_0, a_3]$ can cross distinct arms.
\emph{(ii)~No missing arms:} on each arm $\gamma : [0, R] \to G$ parameterized by arclength from $z$, we have $\|\gamma(0) - p\| \le h < a_1 + h$ whereas $\|\gamma(R) - p\| \ge \|\gamma(R) - z\| - h \ge \lambda R - h = a_3 + h > a_1 + h$ by \eqref{eq:chord}. By continuity, $\gamma(t^*) \in G$ satisfies $\|\gamma(t^*) - p\| = a_1 + h$ for some $t^* \in (0, R)$, so a sample $q \in P$ with $\|q - \gamma(t^*)\| \le h$ satisfies $\|q - p\| \in [a_1, a_1 + 2h] = [a_1, a_2]$, and its label $x_q$ lies on the same arm because $d_G(x_q, \gamma(t^*)) \le 2h/\lambda < \min\{2(a_0 - 2h), g - 2R\}$.
\emph{(iii)~No arm splitting:} if $q, q'$ both lie in $[a_1, a_2]$ with labels $x_q = \gamma(t), x_{q'} = \gamma(t')$ on the same arm, then every $t''$ between $t$ and $t'$ satisfies $a_1 - 2h \le t'' \le (a_2 + 2h)/\lambda$. For every sample $r \in P$ within $h$ of the intervening subarc $\gamma([t, t'])$, choosing $\gamma(t'')$ with $\|r - \gamma(t'')\| \le h$ gives via \eqref{eq:chord} and the triangle inequality
\begin{align*}
  \|r - p\| &\ge \lambda(a_1 - 2h) - 2h = a_0, \\
  \|r - p\| &\le \|r - \gamma(t'')\| + \|\gamma(t'') - z\| + \|z - p\| \le t'' + 2h \le \frac{a_2 + 2h}{\lambda} + 2h = a_3,
\end{align*}
so the entire subarc chain remains inside $[a_0, a_3]$ without requiring radial monotonicity of curved edges.
Thus Step~1 counts exactly $\deg(v) \ne 2$ components in Case~(1) (marking $p$) and $2$ components in Case~(2) (leaving $p$ unmarked).

\emph{Claim B (Bijective single-linkage vertex clustering).}
Every canonical vertex $v \in V$ admits at least one $p \in P$ with $\|p - v\| \le h$, which is marked by Claim~A.
Conversely, if $p \in P$ is marked, Claim~A forces $d_G(x_p, V) \le R$, so there exists $v \in V$ with $\|p - v\| \le \|p - x_p\| + d_G(x_p, v) \le R + h = E$.
Partitioning all marked samples by this nearest canonical vertex $v$: within any class $v$, any two marked points satisfy $\|p - p'\| \le \|p - v\| + \|p' - v\| \le 2E$, forming a clique in Step~2; between distinct canonical vertices $v \ne w$, \eqref{eq:chord} and \eqref{eq:app-scale-ineq} give $\|v - w\| \ge \lambda g > 4E$, so $\|p - q\| \ge \|v - w\| - 2E > 2E$, ruling out inter-class links and single-linkage chaining regardless of sample density (and independent of arm counts at intermediate distances $h < \|p - v\| \le E$).
Hence $\widehat V$ is in bijection with $V$, with $\|p_v - v\| \le E$ for every $v \in V$.

\emph{Claim C (Excision and complete elimination of spurious fragments).}
After deleting $\bigcup_{v \in V} B^\circ(p_v, \allowbreak E + a_0)$ in Step~3, every surviving sample $q$ satisfies $\|q - p_v\| \ge E + a_0$, whence $d_G(x_q, v) \ge \|x_q - v\| \ge \|q - p_v\| - \|p_v - v\| - \|q - x_q\| \allowbreak\ge a_0 - h$ for every $v \in V$.
Any path in $G$ between distinct open canonical edges must pass through $V$ and thus has arclength at least $2(a_0 - h) > J_h$, so no surviving $4h$-link can cross distinct open edges or distinct vertex-free circles.
For each canonical edge $e$ of arclength $\ell_e \ge g$ (including self-edges), parameterize its core $C_e := e([F, \ell_e - F])$, which is nonempty since $2F < g$.
Every $y \in C_e$ satisfies $d_G(y, V) \ge F$ and $F < g$, so \eqref{eq:chord} gives $\|y - v\| \ge \lambda F$ for all $v \in V$, and every $h$-close sample $q$ of $C_e$ satisfies $\|q - p_v\| \ge \lambda F - E - h = E + a_0$, surviving deletion and forming one connected set inside a single surviving component $P_e$ by Claim~A.
Moreover, for any $q \in P$ within $h$ of $y \in C_e$, the triangle inequality gives $\|x_q - y\| \le 2h$, whence $d_G(x_q, y) \le 2h/\lambda < F$; because $d_G(y, V) \ge F$, the shortest path cannot cross $V$, forcing $x_q \in e$ and ensuring every surviving sample in $P_e$ belongs to the open edge $e$.
In addition, a sample $q_{\mathrm{mid}}$ within $h$ of the edge midpoint $e(\ell_e/2)$ satisfies $\|q_{\mathrm{mid}} - p_v\| \ge \lambda \min(\ell_e/2, g) - E - h \ge \lambda g/2 - E - h > H_c$ for all $v \in V$, so $P_e$ passes the retention test.
Conversely, if a surviving component $C$ contains any witness $q$ with $\min_{v \in V}\|q - p_v\| \ge H_c$, then $d_G(x_q, v) \ge \|x_q - v\| \ge H_c - E - h = F$ for all $v \in V$, forcing $x_q \in C_e$ for a unique canonical edge $e$ (or onto a vertex-free circle) and hence $\|q - x_q\| \le h$ places $q \in P_e$, so $C = P_e$.
This eliminates every spurious boundary fragment. For any vertex-free circle $G_e$ (setting $C_e := G_e$), every sample $q$ with $x_q \in G_e$ satisfies $d_G(x_q, v) = \infty$ for all $v \in V$ and hence $\|q - p_v\| \ge \lambda g - E - h > H_c > E + a_0$ by \eqref{eq:chord} (with $\min \varnothing = +\infty$ when $V = \varnothing$), so $G_e$ survives completely and forms one retained component $P_e$ with $S_e = \varnothing$.

\emph{Claim D (Multigraph contact sets and self-edge half-edge incidences).}
For any canonical edge $e$ with endpoints $(v_0, v_1)$ and core endpoints $e(t_0), e(t_1)$ at $t_0 := F$, $t_1 := \ell_e - F$, covering samples $q_0, q_1 \in P_e$ within $h$ of $e(t_0), e(t_1)$ satisfy $\|q_i - p_{v_i}\| \le d_G(e(t_i), v_i) + E + h = F + E + h = H_c$, so $\{v_0, v_1\} \subseteq S_e$.
Conversely, any non-incident vertex $w \notin \{v_0, v_1\}$ satisfies $d_G(y, w) \ge g$ for all $y \in e$, so \eqref{eq:chord} gives $\|q - p_w\| \ge \lambda g - E - h > H_c$ for every $q \in P_e$, proving $S_e = \{v_0, v_1\}$.
Because every degree-$1$ leaf endpoint is itself a canonical vertex in $V$ ($\deg = 1 \ne 2$), every leaf edge has $|S_e| = 2$; thus $|S_e| = 1$ ($S_e = \{v\}$) occurs if and only if both half-edges $(e, 0), (e, 1)$ of $e$ attach to the same canonical vertex $v$ (a self-edge), whose two collar witnesses $q_0, q_1 \in P_e$ satisfy $d_G(x_{q_i}, e(t_i)) \le 2h/\lambda$ and hence $d_G(x_{q_0}, x_{q_1}) \ge \min\{2F, \ell_e - 2F\} - 4h/\lambda > 2h/\lambda$ (since $2F > J_h$ and $\ell_e - 2F \ge g - 2F > 4E + 4h > J_h$), while $|S_e| = 0$ occurs if and only if $P_e$ is a vertex-free circle.
Recording one edge per retained component $P_e$ recovers the exact canonical multigraph with all parallel-edge and self-edge multiplicities.

\emph{Claim E (Finite termination of rational polygonal realization).}
Enumerate rational polygonal drawings in stages of increasing combined complexity (total segment count plus maximum numerator/denominator bit-length, each stage being finite); under an exact ordered-field arithmetic model, segment disjointness outside shared endpoints and the four strict open-neighborhood predicates in \eqref{eq:app-poly-tests} are finitely decidable at each candidate drawing $Q$.
Any valid output $Q$ is homeomorphic to $G$ by construction and obeys $d_H(Q, G) \le d_H(Q, P) + d_H(P, G) < 3h$.
To prove finite termination, observe that on the true graph $G$, $\|v - p_v\| \le E < E + h$, $d_H(P, G) \le h < 2h$, $P_e \subset G_e^{(<2h)}$ since every $q \in P_e$ has $x_q \in G_e$ at distance $\le h$, and every $y \in G_e$ lies within arclength $F$ of $C_e$ (whose every point has a sample in $P_e$ within $h$), giving $G_e \subset P_e^{(<F + h + \eps)}$ for any $\eps > 0$, hence strict slack $< F + 2h$.
Subdivide every piecewise-$C^2$ canonical arc of $G$ (retaining any suppressed degree-$2$ corners as subdivision joints and placing $\ge 3$ subdivision nodes on every self-edge and circle) at arclength mesh $\delta \downarrow 0$ to obtain inscribed polygons $G_\delta \to G$ uniformly.
We claim $G_\delta$ is injective (hence embedded in $\R^D$) for all sufficiently small $\delta > 0$: if not, coincident points $G_{\delta_m}(\alpha_m) = G_{\delta_m}(\beta_m)$ with distinct abstract graph parameters $\alpha_m \ne \beta_m$ along $\delta_m \downarrow 0$ pass by compactness to a common limit $\alpha = \beta \in G$ by injectivity of $G$.
If $\alpha_m, \beta_m$ lie on the same smooth half-arc near $\alpha$, orthogonal projection onto its unit tangent (or one-sided tangent at a joint) is strictly monotone along fine chords.
If instead $\alpha$ is a joint and $\alpha_m, \beta_m$ approach along two distinct incident unit-speed half-arcs $\gamma_i, \gamma_j$, \eqref{eq:chord} gives $\|\gamma_i(t) - \gamma_j(t)\| \ge 2\lambda t$ for small $t > 0$; this forces distinct unit outgoing tangents $\|\gamma_i'(0) - \gamma_j'(0)\| \ge 2\lambda > 0$, so their fine chords lie in pairwise disjoint narrow cones meeting only at $\alpha$, contradicting $G_{\delta_m}(\alpha_m) = G_{\delta_m}(\beta_m)$ in all cases.
Perturbing the vertices of an embedded $G_\delta$ (with $\delta$ small enough to satisfy \eqref{eq:app-poly-tests} with strict slack) to nearby rational coordinates $\mathbb{Q}^D$ preserves injectivity, distinct outgoing self-edge rays, and all four strict inequalities in \eqref{eq:app-poly-tests}, guaranteeing finite termination in any ambient dimension $D \ge 2$.
\end{proof}

\paragraph{Candidate-cover sufficiency.}
Because Theorem~\ref{thm:energy}'s deterministic margins hold pointwise at every $x \in K$, replacing the uniform spatial net of $K$ in Theorem~\ref{thm:matching} by \emph{any} finite candidate set $\mathcal{C} \subset K$ that $r$-covers $G$ ($G \subseteq \mathcal{C}^{(r)}$) requires zero additional constants.
Indeed, for every $y \in G$, some $p \in \mathcal{C}$ satisfies $\|p - y\| \le r$, so $p \in G^{(r)}$ is accepted into $P := \{p \in \mathcal{C} : A_r(p) \le b_r + C_{\mathrm{th}}\}$, giving $G \subseteq P^{(r)}$.
Conversely, Theorem~\ref{thm:energy} enforces $P \subseteq G^{(C_{\mathrm{out}} r)}$; since $C_{\mathrm{out}} \ge 1$, we obtain $d_H(P, G) \le C_{\mathrm{out}} r$ and thus $\widehat G \simeq G$ under the identical population $L^2$ threshold \eqref{eq:matching-upper}.

For a stochastic candidate proposal (such as coarse-scale denoising transport), suppose $\Pr(G \subseteq \mathcal{C}^{(r)}) \ge 1 - \delta_{\mathrm{cov}}$ and independent randomized quadrature evaluates $A_r$ on $\mathcal{C}$ to tolerance $\eps_{\mathrm{MC}} = 1/2$ with failure probability at most $\delta_{\mathrm{MC}}$.
For every realization $\mathcal{C}$ satisfying $G \subseteq \mathcal{C}^{(r)}$, independent quadrature ensures $\Pr(\widehat G \simeq G \mid \mathcal{C}) \ge 1 - \delta_{\mathrm{MC}}$; taking expectations over $\mathcal{C}$ yields $\Pr(\widehat G \simeq G) \ge (1 - \delta_{\mathrm{cov}})(1 - \delta_{\mathrm{MC}}) \ge 1 - \delta_{\mathrm{cov}} - \delta_{\mathrm{MC}}$, using at most $|\mathcal{C}| \lceil 2 W_r^2 \log(2|\mathcal{C}|/\delta_{\mathrm{MC}})\rceil$ energy-evaluation queries, where $W_r := 64(c_T b_r + b_r^2/2)$ and $b_r := \log(S/r)$.
This query count is independent of ambient dimension $D$ whenever $|\mathcal{C}|$ scales with one-dimensional graph covering complexity rather than ambient volume.

\paragraph{Explicit constant scaling and comparison with prior reconstruction theorems.}
Every constant in Lemma~\ref{lem:cover} and Theorem~\ref{thm:matching} is independent of ambient dimension $D$, while the recursive factor $L_\lambda$ grows as $\lambda$ decreases ($L_\lambda|_{\lambda=1} = 85$, $L_{0.5} = 748$, $L_{0.25} = 12{,}076$, and $L_{1/7} = 148{,}033$), yielding $\tau \approx 2.08\times 10^{-9}$ under Proposition~\ref{prop:witness}'s constants on $K = \overline{B}(0, 2)$ with $S = 1$ ($M = 8$, $C_{\mathrm{out}} \approx 23.16$).
Theorem~\ref{thm:matching} establishes sharp minimax scaling in $\rho$ across all $a \ge 0$ with explicit dimension-free constants, and empirical recovery succeeds at much larger noise floors $s$.
Table~\ref{tab:app-recon-cmp} compares Lemma~\ref{lem:cover} with classical metric-graph reconstruction guarantees.

\begin{table}[ht]
\caption{Comparison of Lemma~\ref{lem:cover} with classical metric-graph reconstruction guarantees.}
\label{tab:app-recon-cmp}
\centering
\footnotesize
\setlength{\tabcolsep}{3pt}
\renewcommand{\arraystretch}{1.08}
\begin{tabular*}{\textwidth}{@{\extracolsep{\fill}}>{\raggedright\arraybackslash}p{0.19\textwidth} >{\raggedright\arraybackslash}p{0.18\textwidth} >{\raggedright\arraybackslash}p{0.23\textwidth} >{\raggedright\arraybackslash}p{0.19\textwidth} >{\raggedright\arraybackslash}p{0.15\textwidth}@{}}
\toprule
Result & Input & Main Geometric Conditions & Guaranteed Output & Ambient Error \\
\midrule
\citet{aanjaneya2012metric}, Thms.\ 1--2 & Dense local $(\eps, R)$-metric approx. & Min.\ edge length and admissible reconstruction scale & Homeomorphism and intrinsic metric approx. & No ambient $d_H$ bound stated \\
\citet{lecci2014metric}, Prop.\ 4 & Euclidean sample dense in tubular nghbd. & Min.\ edge length, edge reach, junction angles, global reach & Pseudograph isomorphism & No embedded $d_H$ bound stated \\
\textbf{Lemma~\ref{lem:cover} (Ours)} & \textbf{Arbitrary finite $P$ with $d_H(P, G) \le h$} & \textbf{Min.\ canonical edge length and truncated chord bound \eqref{eq:chord}} & \textbf{Canonical multigraph and injective polygonal realization} & \textbf{$d_H(\widehat G, G) < 3h$} \\
\bottomrule
\end{tabular*}\par
\vspace{2pt}
{\raggedright\scriptsize \citet{aanjaneya2012metric} include vertex-free circles in Definition~4 and discuss self-loops in their implementation; \citet{lecci2014metric} explicitly define pseudographs with parallel edges, self-loops, and multiplicities. Lemma~\ref{lem:cover} works directly from any finite point cloud $P$ within Hausdorff distance $h$ of $G$ under \eqref{eq:chord}, treats disconnected components and vertex-free circles explicitly in its proof, and pairs canonical multigraph recovery with an injective ambient realization within $3h$ (see also \citealp{fritze2024reeb} for Reeb-graph reconstruction under Hausdorff noise).\par}
\end{table}

\paragraph{Why the finite-query instantiation of Theorem~\ref{thm:matching} uses randomized quadrature and unconditional covers.}
In worst-case population $L^2$ analysis, any fixed finite set of space--scale quadrature nodes can be perturbed on arbitrarily small neighborhoods without inflating $L_{p,\Lambda}(\tilde u)$.
Likewise, for any continuous schedule $\Lambda$ without an atom at $s$, any threshold $c > 0$, and a smooth cutoff $\chi_\eps(\sigma) \in [0, 1]$ supported on $[s, s+\eps]$ with $\chi_\eps(s) = 1$, the perturbed field $v_\eps := (1-\chi_\eps) u_p + \chi_\eps (c+1) e_1$ violates $\|\tilde u(x, s)\| \le c$ everywhere while obeying $L_{p,\Lambda}(v_\eps) \le ((c+1)^2 + D)\Lambda([s, s+\eps]) \to 0$ as $\eps \downarrow 0$ (in particular ruling out worst-case guarantees for the $0.85$ score-norm pre-screen of Appendix~\ref{app:exp}).
Our finite-query instantiation of Theorem~\ref{thm:matching} therefore pairs unconditional $r$-covers with randomized Monte Carlo quadrature, while the neural experiments adopt fixed-scale screening and rotated cross-polytope quadrature for query efficiency and ablate both choices in Table~\ref{tab:app-decoder}.

\begin{proof}[Proof of Theorem~\ref{thm:matching}]
Set $\tau := \min\{1,\, \lambda\xi / (4 L_\lambda C_{\mathrm{out}})\}$ and $r := \tau\rho$.
Since $s \le r < S$ and $\sigma^a \ge r^a$ on $[r, S]$, we have $B_r \le L_{p,\Lambda}(\tilde u) / (C_a r^a) \le c_* r$ whenever \eqref{eq:matching-upper} holds.
Evaluating $A_r(x)$ on any finite $r$-cover $\mathcal{C} \subset K$ of $G$ via Theorem~\ref{thm:energy} yields an accepted cloud $P$ with $d_H(P, G) \le C_{\mathrm{out}} r =: h$, which satisfies $L_\lambda h \le \lambda \rho_g / 4 < \lambda \rho_g / 2$.
Applying Lemma~\ref{lem:cover} gives $\widehat G \simeq G$ and $d_H(\widehat G, G) < 3 C_{\mathrm{out}} r$; under randomized quadrature with tolerance $\eps_{\mathrm{MC}} = 1/2$, the unit margins of Theorem~\ref{thm:energy} preserve the identical guarantee with probability at least $1-\delta$ for any $\delta \in (0, 1)$.
For the lower bound in \eqref{eq:matching-twosided}, suppose $G, H \in \Gclass(\rho; K, M)$ are non-homeomorphic and satisfy $R_\Lambda^2(G, H) < c_* \tau^{a+1} C_a \rho^{a+1}$.
Pick finite $r$-covers $\mathcal{C}_G, \mathcal{C}_H \subset K$ of the compact graphs $G, H$ and form their union $\mathcal{C} := \mathcal{C}_G \cup \mathcal{C}_H$, which $r$-covers both graphs.
Applying the deterministic extractor (with fixed tie-breaking and the shared class constants) on $\mathcal{C}$ to the optimal mixture score $v_{t^*}$ of Theorem~\ref{thm:resolution} must satisfy both $\widehat G \simeq G$ and $\widehat G \simeq H$, contradicting $G \not\simeq H$.
(For constructive recovery of an unknown $G \in \Gclass(\rho; K, M)$ when $K$ is bounded, any finite $r$-net of $K$ supplies a valid cover.)
Combining this lower bound with Proposition~\ref{prop:witness} (for $0 \le a < 8$ with $\rho_a = 1/10$) and Proposition~\ref{prop:arbitrary-k} (for general fixed $a \ge 0$ with $k = \max\{2, \lfloor a/2 \rfloor + 1\}$ and $\rho_a = 1/[10(2k-1)]$) yields \eqref{eq:matching-twosided}.
\end{proof}

\section{Experimental Protocols and Supplementary Results}
\label{app:exp}

\paragraph{Architecture, optimization, and schedules.}
All neural score networks share an identical continuous-space architecture comprising $48$ multiscale random Fourier frequencies ($96$ sine--cosine coordinate channels), Fourier $\log\sigma$ embeddings, and five residual SiLU blocks of width $256$ with additive noise-level conditioning.
Models are trained via standard mini-batch DSM, minimizing $\E[\|u_\theta(Y+\sigma Z, \sigma) + Z\|^2]$ over independent $Y \sim \mu_G$, $Z \sim \mathcal{N}(0, I_D)$, and $\sigma \sim \Lambda$, using AdamW with weight decay $10^{-2}$, a cosine learning-rate schedule from $2\times 10^{-3}$ to $6\times 10^{-5}$, and exponential moving average decay $0.995$.
For power-law probability schedules $\dd\Lambda(\sigma) = C_a \sigma^a\,\dd\log\sigma$ on $[s, S]$, normalization gives $C_0 = 1/\log(S/s)$ and $C_a = a/(S^a - s^a)$ for $a \ne 0$, with corresponding normalized excess risk denoted $L_a$ (and $L_{\log} := L_0 = B_s / \log(S/s)$ when $\log\sigma$ is drawn uniformly on $[\log s, \log S]$).
In all controlled benchmarks, analytic scores evaluate validation excess risk ($L_p = L_{\log}$ in Table~\ref{tab:neural-dsm}, or $L_a, L_{\log}$ in Table~\ref{tab:app-pendant}, reported as normalized mean squared risk across all neural tables) for diagnostics only, whereas every graph extractor queries exclusively the learned or empirical score field.

\paragraph{Three-stage implementation across theoretical, KDE, and neural settings.}
Across all experiments, the core truncated weak denoising energy~\eqref{eq:trunc-energy} uses the same functional form with empirical constants $c_T = 1$, logarithmic cap $64[1 + \log(\sigma/s)]$, and fixed acceptance cutoff $\theta_s := b_s + 1.1 = \log(S/s) + 1.1$.
Table~\ref{tab:app-impl} summarizes how candidate construction, numerical integration, and discrete graph reconstruction differ across the theoretical analysis, paired KDE trials, and trained neural DSM benchmarks; Table~\ref{tab:app-benchmarks} lists all benchmark invariants, operating noise windows, and training budgets.
Candidate pre-screening applies $\|\tilde u\| \le 2.35/2.5$ on the two-level KDE grids and the score-norm filter $\|\tilde u(\cdot, s)\| \le 0.85$ after coarse denoising transport in neural decoding; all cover and query-budget hyperparameters were fixed on a held-out development seed ($101$) excluded from evaluation.

\begin{table}[ht]
\caption{Comparison of the three decoding stages across theoretical guarantees, paired KDE trials, and trained neural DSM benchmarks. All three share the same truncated weak denoising energy~\eqref{eq:trunc-energy}.}
\label{tab:app-impl}
\centering
\footnotesize
\setlength{\tabcolsep}{2.5pt}
\renewcommand{\arraystretch}{1.08}
\begin{tabular*}{\textwidth}{@{\extracolsep{\fill}}>{\raggedright\arraybackslash}p{0.18\textwidth} >{\raggedright\arraybackslash}p{0.27\textwidth} >{\raggedright\arraybackslash}p{0.24\textwidth} >{\raggedright\arraybackslash}p{0.26\textwidth}@{}}
\toprule
Stage / Property & Theoretical (Thm.~\ref{thm:matching}) & Paired KDE (Sec.~\ref{sec:exp-kde}) & Neural DSM (Sec.~\ref{sec:exp-dsm}) \\
\midrule
Candidate sites $\mathcal{C}$ & Any finite $r$-cover of $G$ in $K$ & Two-level spatial grid & $8{,}192$ Sobol + $3$ coarse steps \\
Candidate pre-screen & None required & $\|\tilde u\| \le 2.35$ / $2.5$ on grids & $\|\tilde u(\cdot,s)\| \le 0.85$ after transport \\
Weak-energy statistic & Eq.~\eqref{eq:trunc-energy}, cutoff $b_r + C_{\mathrm{th}}$ & Eq.~\eqref{eq:trunc-energy}, cutoff $b_s + 1.1$ & Eq.~\eqref{eq:trunc-energy}, cutoff $b_s + 1.1$ \\
Numerical evaluation & Randomized MC (poly in $b_r$, ind.\ of $D$) & $4$-GL $\times$ $3^D$ GH quadrature & $8$-GL $\times$ cross-polytope ($16D$) \\
Graph reconstruction & Lemma~\ref{lem:cover} annular + realization & Practical annular + refinement & $0.83s$-thinned ball-cover + tip ref. \\
Primary validation role & Worst-case $L^2$ minimax bound & Mechanism \& spike stability & Finite-scale neural extraction \\
\bottomrule
\end{tabular*}
\end{table}

\begin{table}[ht]
\caption{Summary of benchmark graph invariants (canonical $|V|, |E|$), operating noise windows $[s, S]$, fixed weak-energy cutoffs $b_s + 1.1$, and training budgets across Sections~\ref{sec:exp-kde}--\ref{sec:exp-dsm} and the controlled $(a, \rho)$ / mixture studies ($^\star$plus one vertex-free circle on 5-Comp; VascularTree-2D includes two vascular loops; Severe Spikes in Table~\ref{tab:app-mech} perturbs 5-Comp with localized spikes of heights $25, 100, 500$).}
\label{tab:app-benchmarks}
\centering
\footnotesize
\setlength{\tabcolsep}{3pt}
\renewcommand{\arraystretch}{1.05}
\begin{tabular*}{\textwidth}{@{\extracolsep{\fill}}l c cc cc rrr@{}}
\toprule
Benchmark & $D$ & $(\beta_0, \beta_1)$ & $(|V|, |E|)$ & $[s, S]$ & $b_s{+}1.1$ & Steps / $N$ & Batch & Seeds \\
\midrule
5-Comp KDE (Sec.~\ref{sec:exp-kde}) & $2, 3$ & $(5, 1)$ & $(13, 9^\star)$ & $[0.040, 0.135]$ & $2.32$ & $1\text{k}$--$64\text{k}$ & -- & $5$/cell \\
MultiScale (Table~\ref{tab:app-mech}) & $2$ & $(1, 2)$ & $(6, 7)$ & $[0.033, 8.0]$ & $6.59$ & Analytic & -- & $20$ \\
UrbanGrid-2D (Sec.~\ref{sec:exp-dsm}) & $2$ & $(1, 5)$ & $(15, 19)$ & $[0.072, 8.0]$ & $5.81$ & $15{,}000$ & $256$ & $5$ \\
VascularTree-2D (Sec.~\ref{sec:exp-dsm}) & $2$ & $(1, 2)$ & $(10, 11)$ & $[0.072, 8.0]$ & $5.81$ & $3{,}800$ & $256$ & $5$ \\
NeuralArbor-3D (Sec.~\ref{sec:exp-dsm}) & $3$ & $(1, 2)$ & $(13, 14)$ & $[0.056, 8.0]$ & $6.06$ & $4{,}800$ & $256$ & $5$ \\
EmbeddedLoops-8D (Sec.~\ref{sec:exp-dsm}) & $8$ & $(1, 3)$ & $(2, 4)$ & $[0.095, 8.0]$ & $5.53$ & $4{,}800$ & $256$ & $3$ \\
PendantLoop-2D ($\rho \in [0.05, 0.14]$) & $2$ & $(1, 1)$ & $(2, 2)$ & $[\rho/5, 0.5]$ & $3.98$--$5.01$ & $4\text{k}$--$128\text{k}$ & $256$ & $5$/cell \\
\bottomrule
\end{tabular*}
\end{table}

\newpage
\paragraph{Experimental protocols.}
\begin{itemize}
\setlength{\itemsep}{2pt}
\item \emph{Numerical resolution laws (Section~\ref{sec:exp-res}).}
Seven non-homeomorphic pairs from five families (Table~\ref{tab:app-res}) are evaluated on $[1/32, 2]$ using composite Gauss--Legendre quadrature (half-gap $L = 0.38$, unequal-lane weight $0.25$, bridge mass $w = 0.08$, circle-gap length $\delta = 0.32$, witness mass $\rho = 0.064$), with pointwise heat-flow checks at $\sigma \in \{0.19, 0.47\}$ and $t \in \{0.19, 0.50, 0.78\}$.
Under this log-uniform schedule on $[1/32, 2]$, parallel-corridor resolution across $L \in [1/2048, 28]$ peaks at $R_{\log}^2 = 0.167$ and falls below $10^{-9}$ at both extremes. In a separate floor-sweep experiment with $L = 1$ and $S = 10$, decreasing $s$ from $2^{-4}$ to $2^{-8}$ at $a = 2$ stabilizes $R_\Lambda^2 / C_2$ at $0.222$ while cross-risk $L_p(u_q)/C_2$ grows from $2.95$ to $5.72$.
On the witness grid of Proposition~\ref{prop:witness} ($144$ combinations across $a \in [0, 7.5]$, $\rho \in [0.002, 0.064]$, $D \in \{2, 3, 8\}$ with $s = \rho/4$ and $S = 1$), log-log fits follow slope $a+1$ with $R^2 > 0.999997$ and maximum relative cross-dimension discrepancy $8.9\times 10^{-16}$.
To test Theorem~\ref{thm:resolution}'s optimal shared score $v_{t^*}$ directly against weak-energy decoding (Table~\ref{tab:app-mixture}), we construct exact analytic scores on $[s, S] = [\rho/5, 0.5]$ ($a = 0$, $\rho \in \{0.10, 0.05\}$) for PendantLoop-2D$(\rho)$ ($G$, $\beta_1 = 1$) and its centroid-matched collinear tree alternative ($H$, $\beta_1 = 0$). We sweep both the linear score path $v_\eta = (1-\eta)u_{G/H} + \eta v_{t^*}$, which satisfies $L_{G/H}(v_\eta) = \eta^2 R_{\log}^2$ identically (writing $L_G := L_{p,\log}$ and $L_H := L_{q,\log}$), and the clean-mixture score path $v_t = \sigma\nabla\log(t p_\sigma + (1-t)q_\sigma)$, which is an exact diffusion score at every $t \in [0, 1]$.

\item \emph{Paired KDE and factorial mechanism ablations (Section~\ref{sec:exp-kde}).}
In Table~\ref{tab:app-kde}, each KDE trial integrates~\eqref{eq:trunc-energy} over $[0.04, 0.135]$ via deterministic $4$-level Gauss--Legendre by $3^D$ Gauss--Hermite quadrature on a two-level filtered grid, followed by a practical annular extractor based on Lemma~\ref{lem:cover} and local posterior refinement at fixed incidence; the pointwise tracing baseline (\texttt{Pt.-Trace}) discovers junctions and traces edges from local score and Hessian estimates at $\sigma \in \{0.095, 0.12\}$.
Writing $\ell_\sigma(x, Z) := \|\tilde u(x+\sigma Z, \sigma) + Z\|^2$ for the unclipped single-scale residual (and $\min\{\ell_\sigma, T_s(\sigma)\}$ for its clipped version), factorial mechanism trials (Table~\ref{tab:app-mech}) compare pointwise score-norm, single-scale Gaussian ($b_s \E_Z[\ell_\sigma]$ at $\sigma \in \{s, \sqrt{sS}\}$, plus $\sigma = 0.18$ on MultiScale), and multi-scale Gaussian probes, with and without clipping $T_s(\sigma)$, using matched scrambled-Sobol Gaussian Monte Carlo budgets ($64$ draws/site on the same $40$ paired KDE trials; $128$ draws/site on low-risk multi-scale and severe near-graph spike settings).
For the analytical endpoint-spike construction of Appendix~\ref{app:energy} on $[0, 1]e_1$ ($s = 0.02$, $S = 1$, $\Delta = 4$), unclipped probes reject $x = 0$ across all $4/4$ tested tail thresholds $k \in \{2.5, 3.0, 3.5, 4.0\}$ versus $0/4$ with clipping; at $k = 4.0$ ($B_s/s = 1.30$), the spike shifts the unclipped energy by $+4.004$ versus $+0.0019$ with clipping.

\item \emph{Neural DSM extraction, independent probing, and query-matched comparison (Section~\ref{sec:exp-dsm}).}
EmbeddedLoops-8D is constructed with affine rank eight using four curved paths in a randomly rotated orthonormal basis.
Practical direct decoding starts from $8{,}192$ scrambled Sobol sites, applies three coarse denoising steps, retains sites with $\|\tilde u(x, s)\| \le 0.85$, applies one $0.65s$ refinement step and $0.43s$ density pre-thinning, and integrates~\eqref{eq:trunc-energy} across $[s, 8.0]$ via $8$-level Gauss--Legendre quadrature with one antithetic rotated cross-polytope ($2D$ directions) per level ($16D$ queries/site), followed by $0.83s$-thinned ball-cover reduction at link radius $3s$ and degree-$1$ tip refinement.
Independent of candidate proposals and score-norm pre-screening, we separately evaluate $A_s(x)$ on every final network across a deterministic $0.6s$-mesh of the ground-truth support, $128$ uniform probes inside designated inter-branch corridor slabs, and $256$ background probes at distance $\ge 3s$ (Table~\ref{tab:app-probes}).
For the query-matched comparison, we record each trained network's exact total queries $Q_i \in [53.9\text{k}, 79.4\text{k}]$ (mean $64.9\text{k}$, including proposals and tip refinement) and evaluate shared-extractor PF-Cover across four budgets: original ($2{,}048$ trajectories at $25$ function evaluations, NFE), sample-matched $1{\times}Q$ ($\lceil Q_i/25\rceil \times 25$ NFE), step-matched $1{\times}Q$ ($2{,}048 \times \text{odd NFE}_i \ge Q_i$), and doubled $2{\times}Q$ ($2\lceil Q_i/25\rceil \times 25$ NFE), alongside $1{\times}Q$ and $2{\times}Q$ relative neighborhood graph PF-RNG and Zero-Cover.
To test post-processing sensitivity on the same $18$ trained networks (Table~\ref{tab:app-sens}), we sweep all $25$ pairs of thinning radius $\{0.50, 0.70, 0.83, 1.00, 1.20\}s$ and ball-cover link radius $\{2.0, 2.5, 3.0, 3.5, 4.0\}s$ for Weak-Energy Cover, $1{\times}Q$ PF-Cover, and $2{\times}Q$ PF-Cover.
To isolate the effect of candidate pre-screening and deterministic quadrature on the same $18$ networks (Table~\ref{tab:app-decoder}), we ablate both the $0.85$ pre-screening threshold (comparing default, \texttt{Screen-only} without weak energy, relaxed $1.50$, no threshold with the $0.65s$ refinement step, and no threshold/step) and deterministic quadrature (comparing against continuous stratified randomized Monte Carlo with $8$ uniform log-scale bins $\times$ $16$ or $32$ i.i.d.\ Gaussian draws per site and Appendix~\ref{app:energy}'s exact i.i.d.\ importance-sampled MC at $512$ draws/site).

\item \emph{Controlled neural recovery across feature scales and power-law exponents (PendantLoop-2D).}
To observe how neural recovery behaves when varying both $\rho$ and $a$ on one controlled graph family, we construct PendantLoop-2D$(\rho)$ by attaching a circle of radius $\rho$ and mass $\rho$ centered at $(1+\rho, 0)$ to a horizontal stem $[-1, 1]\times\{0\}$ of mass $1-\rho$.
Exact pairwise minimax risk $R_\Lambda^2 / C_a$ against the centroid-matched tree alternative $[(1,0), (1+2\rho, 0)]$ follows log-log slopes $1.0009$, $2.0015$, and $2.9966$ ($R^2 > 0.999999$) for $a \in \{0, 1, 2\}$ (Appendix~\ref{app:witness}).
We train $60$ neural networks across four scales $\rho \in \{0.05, 0.075, 0.10, 0.14\}$, three continuous inverse-CDF power-law schedules $a \in \{0, 1, 2\}$, and five paired seeds: $a = 0$ and $a = 1$ share an identical $4{,}000$-step cosine-LR training budget with nine matched checkpoints, while $a = 2$ uses longer training budgets ($28{,}000$--$128{,}000$ steps) to resolve the smaller loops (Figure~\ref{fig:app-pendant}, Table~\ref{tab:app-pendant}).
\item \emph{Reproducibility details (geometries, seeds, solvers, and extraction rules).}
Full graph coordinates, arc parameters, and per-edge linear densities $w_e$ for UrbanGrid-2D, VascularTree-2D, and NeuralArbor-3D are archived in \texttt{data/benchmark\_geometries.json} of the supplementary package; clean samples draw an edge with probability $\Pr(E = e) = w_e \ell_e / \sum_j w_j \ell_j$ followed by uniform arclength sampling along $e$.
EmbeddedLoops-8D embeds four curved arcs of affine rank eight using a deterministic QR orthonormal basis (seed $8219$); 5-Comp places five separated 2D/3D components (including a parallel corridor and a vertex-free circle) as specified in \texttt{exp\_kde\_stability.py}; and MultiScale (MultiScaleLoopCorridor-2D, combining a $1.2$-radius macro loop, a $0.14$-radius small loop, and a $0.10$ half-gap corridor) is specified in \texttt{corridor\_scene.py} and \texttt{exp\_mechanisms\_and\_budget.py}.
Random seeds are fixed deterministically: neural training uses $\{111, 222, 333, 444, 555\}$ (first three in 8D; seed $101$ held out for pilot design), KDE uses $\{804, \dots, 808\}$, Sobol proposals and deterministic quadrature use $913$ and $914$, independent probes use $4829$, and PF-ODE draws use $\text{seed} + 90001$.
PF-ODE initializes from $\mathcal{N}(0, S^2 I_D)$ (approximating $p_S$), integrates backward on a geometric noise grid via Heun steps with the normalized score, and terminates with one Tweedie posterior-mean update ($25$ NFE $= 12$ two-evaluation Heun steps $+ 1$ final step; tip refinement queries are counted separately).
The practical ball-cover extractor (\texttt{cover\_graph}) performs eight steps: (1)~greedy thinning of accepted sites at radius $0.83s$ by the variant's priority; (2)~enumerating candidate pairs within distance $3s$ in ascending Euclidean length; (3)~adding an edge unless its endpoints are already connected within $6$ hops; (4)~removing components with $< 4$ nodes; (5)~pruning degree-$1$ pendant chains of length $\le 2.5s$ terminating at degree $\ge 3$; (6)~contracting junctions within $2.5s$ along $1$- or $2$-hop links; (7)~refining degree-$1$ tips without altering incidence; and (8)~suppressing degree-$2$ vertices and testing NetworkX \texttt{MultiGraph} isomorphism.
Empty reconstructions count as topology failures and are excluded from nonempty $d_H$ averages (with nonempty denominators noted); numerical $d_H$ is computed between dense reference meshes and polylines sampled at spacing $0.08s$.
All reported experiments ran on CPU under Python $3.9.6$, NumPy $2.0.2$, SciPy $1.13.1$, PyTorch $2.8.0$, and NetworkX $3.2.1$ with deterministic single-threaded workers.
\end{itemize}

\begin{table}[ht]
\caption{Exact multi-scale pairwise minimax risk across seven graph pairs from five non-homeomorphic families under a log-uniform schedule on $[1/32, 2]$. Maximum relative error across all seven pairs is $3.8\times 10^{-10}$ for the pointwise heat-flow identity and $3.1\times 10^{-9}$ for the integrated log-scale identity; Risk Imbalance reports $|L_p(v_{t^*}) - L_q(v_{t^*})|$.}
\label{tab:app-res}
\centering
\footnotesize
\setlength{\tabcolsep}{3pt}
\renewcommand{\arraystretch}{1.04}
\begin{tabular*}{\textwidth}{@{\extracolsep{\fill}}l rrrr@{}}
\toprule
Graph Pair & Peak $I_{1/2}(\sigma)$ & $t^*$ & $R_{\log}^2$ & Risk Imbalance \\
\midrule
Parallel corridor (equal) & 0.618048 & 0.500000 & 0.166648 & $5.55\times 10^{-17}$ \\
Parallel (unequal, barycenter) & 0.416547 & 0.499984 & 0.165953 & $1.45\times 10^{-14}$ \\
Parallel (unequal, dominant) & 0.076657 & 0.380136 & 0.023847 & $1.63\times 10^{-15}$ \\
Weak connecting bridge & 0.018670 & 0.373977 & 0.006645 & $1.73\times 10^{-18}$ \\
Closed vs.\ gapped circle & 0.007539 & 0.386092 & 0.003576 & $1.07\times 10^{-16}$ \\
Two loops vs.\ two bars ($\rho$) & 0.014304 & 0.462274 & 0.001168 & $2.36\times 10^{-17}$ \\
Theta vs.\ dumbbell & 0.105541 & 0.528970 & 0.042559 & $0.00$ \\
\bottomrule
\end{tabular*}
\end{table}

\begin{table}[ht]
\caption{Exact worst-case mixture oracle paths on PendantLoop-2D ($\rho = 0.10$, $[s, S] = [0.02, 0.5]$, $a = 0$, $t^* = 0.4911$, $R_{\log}^2 = 1.329\times 10^{-2}$) against its centroid-matched tree alternative $H$. Left: linear score paths $v_\eta = (1-\eta)u_{G/H} + \eta v_{t^*}$ with exact excess risk $L_{G/H}(v_\eta) = \eta^2 R_{\log}^2$. Right: clean-mixture diffusion scores $v_t = \sigma\nabla\log(t p_\sigma + (1-t)q_\sigma)$ with practical $8$-GL$\times$cross-polytope ($32$ queries/site) offsets $\max \widehat A_s^{\mathrm{det}} - \theta_s$ ($\theta_s := b_s + 1.1$). Bottom panel: high-order continuous reference offsets $\Delta_{\mathrm{ref}} := \max A_s^{\mathrm{ref}} - \theta_s$ at $t^*$, threshold-crossing weights $t_0$, and canonical union isomorphism.}
\label{tab:app-mixture}
\centering
\footnotesize
\setlength{\tabcolsep}{2.5pt}
\renewcommand{\arraystretch}{1.04}
\begin{tabular*}{\textwidth}{@{\extracolsep{\fill}}rr cc cc @{\hspace{10pt}} rrr ccc rr@{}}
\toprule
\multicolumn{6}{c}{Linear Path Toward $v_{t^*}$ ($L = \eta^2 R_{\log}^2$)} & \multicolumn{8}{c@{}}{Clean-Mixture Diffusion Path $v_t = \sigma\nabla\log(t p_\sigma + (1-t)q_\sigma)$} \\
\cmidrule(lr){1-6}\cmidrule(l){7-14}
 & & \multicolumn{2}{c}{From $G$ ($\beta_1{=}1$)} & \multicolumn{2}{c}{From $H$ ($\beta_1{=}0$)} & & & & & & & \multicolumn{2}{c@{}}{$\max \widehat A_s^{\mathrm{det}} - \theta_s$} \\
$\eta$ & $L/R_{\log}^2$ & Iso.\,$G$ & $d_H(G)$ & Iso.\,$H$ & $d_H(H)$ & $t$ & $L_G/R_{\log}^2$ & $L_H/R_{\log}^2$ & Iso.\,$G$ & Iso.\,$H$ & $(\hat\beta_0,\hat\beta_1)$ & Loop & Tree \\
\midrule
$0.00$ & $0.000$ & \textbf{Yes} & $0.0105$ & \textbf{Yes} & $0.0016$ & $1.000$ & $0.000$ & -- & \textbf{Yes} & No & $(1,1)$ & $-0.67$ & $+6.29$ \\
$0.25$ & $0.062$ & \textbf{Yes} & $0.0111$ & \textbf{Yes} & $0.0056$ & $0.900$ & $0.114$ & $3.306$ & \textbf{Yes} & No & $(1,1)$ & $-0.62$ & $+0.43$ \\
$0.50$ & $0.250$ & \textbf{Yes} & $0.0167$ & \textbf{Yes} & $0.0080$ & $0.850$ & $0.189$ & $2.774$ & No & No & $(1,2)$ & $-0.57$ & $-0.07$ \\
$0.65$ & $0.423$ & No & $0.0523$ & \textbf{Yes} & $0.0051$ & $\mathbf{0.491^*}$ & $\mathbf{1.000}$ & $\mathbf{1.000}$ & No & No & $(1,2)$ & $+0.01$ & $-1.42$ \\
$0.75$ & $0.562$ & No & $0.0776$ & No & $0.0561$ & $0.350$ & $1.519$ & $0.625$ & No & No & $(1,0)$ & $+0.39$ & $-1.65$ \\
$0.85$ & $0.722$ & No & $0.0906$ & No & $0.0962$ & $0.150$ & $2.793$ & $0.220$ & No & \textbf{Yes} & $(1,0)$ & $+1.33$ & $-1.66$ \\
$1.00$ & $1.000$ & No & $0.0998$ & No & $0.0978$ & $0.000$ & -- & $0.000$ & No & \textbf{Yes} & $(1,0)$ & $+10.45$ & $-1.61$ \\
\bottomrule
\end{tabular*}\par
\vspace{4pt}
\begin{tabular*}{\textwidth}{@{\extracolsep{\fill}}r r rrrr c r@{}}
\toprule
\multicolumn{8}{c}{High-Order Continuous Reference vs.\ Practical Quadrature at $t^*$, and Union Verification} \\
\midrule
$\rho$ & $t^*$ & $\Delta_{\mathrm{det}}$ (40-pt) & $\Delta_{\mathrm{ref}}$ (cont.) & $t_0^{\mathrm{det}}$ & $t_0^{\mathrm{ref}}$ & Iso.\ $(G \cup H)$ & $d_H(\widehat G, G \cup H)/\rho$ \\
\midrule
$0.05$ & $0.49109$ & $-0.02475$ & $-0.22044$ & $0.48108$ & $0.39046$ & \textbf{Yes} & $0.238$ \\
$0.10$ & $0.49110$ & $+0.01222$ & $-0.15325$ & $0.49686$ & $0.41769$ & \textbf{Yes} & $0.228$ \\
\bottomrule
\end{tabular*}\par
\vspace{2pt}
{\raggedright\scriptsize Practical $\Delta_{\mathrm{det}}$ evaluates the $8$-GL$\times$cross-polytope decoder on $40$ loop angles $\varphi \in [0.3, 2\pi-0.3]$, whereas continuous $\Delta_{\mathrm{ref}}$ uses $48$/$64$-order 2D Gauss--Hermite quadrature of \eqref{eq:exact-kl} (agreeing with direct integration of \eqref{eq:trunc-energy} within $2.6\times 10^{-5}$). The gap between $\Delta_{\mathrm{det}}$ and $\Delta_{\mathrm{ref}}$ reflects the $4$-point cross-polytope quadrature rather than angular discretization, and $t^*$ equalizes $L_G$ and $L_H$ without coinciding with $t_0^{\mathrm{ref}}$. At $t^*$, the practical decoder returns a canonical multigraph isomorphic to $G \cup H$ at both scales.\par}
\end{table}

\begin{table}[ht]
\caption{Finite-sample KDE stability across $40$ paired trials (five seeds per cell sharing identical samples and empirical KDE score fields). Weak-Energy Cover achieves $39/40$ exact canonical isomorphism with zero false bridges (Zero-Cov.: Zero-Cover, score-norm baseline; Tw.-Cov.: Tweedie-Cover, posterior-mean baseline; Pt.-Trace: pointwise tracing; Energy+Ref.: Weak-Energy Cover with local posterior refinement).}
\label{tab:app-kde}
\centering
\footnotesize
\setlength{\tabcolsep}{1.8pt}
\renewcommand{\arraystretch}{1.10}
\begin{tabular*}{\textwidth}{@{\extracolsep{\fill}}cc cccc ccc@{}}
\toprule
 & & \multicolumn{4}{c}{Exact Isomorphism (\%)} & \multicolumn{3}{c@{}}{Hausdorff $d_H\downarrow$} \\
\cmidrule(lr){3-6}\cmidrule(l){7-9}
$D$ & $N$ & Zero-Cov. & Tw.-Cov. & Pt.-Trace & \textbf{Energy} & Tw.-Cov. & Pt.-Trace$^\dagger$ & \textbf{Energy+Ref.\ (mean$\,{\pm}\,$SD)} \\
\midrule
2 & 1k & 0 & 0 & 0 & \textbf{100} & 0.478 & 4.396 & \textbf{\pmval{0.051}{0.026}} \\
2 & 4k & 0 & 0 & 0 & \textbf{100} & 0.339 & 1.726 & \textbf{\pmval{0.020}{0.004}} \\
2 & 16k & 0 & 0 & 0 & \textbf{100} & 0.417 & 1.340 & \textbf{\pmval{0.014}{0.002}} \\
2 & 64k & 0 & 0 & \textbf{100} & \textbf{100} & 0.388 & 0.158 & \textbf{\pmval{0.012}{0.001}} \\
\midrule
3 & 1k & 0 & 0 & 0 & \textbf{80} & 0.529 & 5.939 & \textbf{\pmval{0.069}{0.059}} \\
3 & 4k & 0 & 0 & 0 & \textbf{100} & 0.467 & 4.830 & \textbf{\pmval{0.025}{0.010}} \\
3 & 16k & 0 & 0 & 0 & \textbf{100} & 0.375 & 2.387 & \textbf{\pmval{0.013}{0.002}} \\
3 & 64k & 0 & 0 & \textbf{100} & \textbf{100} & 0.390 & 0.029 & \textbf{\pmval{0.013}{0.001}} \\
\bottomrule
\end{tabular*}\par
\vspace{2pt}
{\raggedright\scriptsize Total false bridges across $40$ trials: $0$ for Energy, $37$ for Tw.-Cov., $35$ for Tweedie-RNG, and $40$ for Zero-Cov.\ and Zero-RNG; Zero-RNG and Tweedie-RNG attained $0\%$ isomorphism in every cell ($d_H \approx 0.284$--$0.300$ for Tweedie-RNG). $^\dagger$Pt.-Trace returned empty graphs on $1/5$ runs at $(2,1\text{k})$ and $2/5$ runs each at $(3,1\text{k})$ and $(3,4\text{k})$, so its $d_H$ averages nonempty outputs; Energy produced $5/5$ nonempty graphs in every cell (unrefined 3D $N=4\text{k}$ $d_H = 0.142$).\par}
\end{table}

\begin{table}[ht]
\caption{Factorial isolation of Gaussian probe perturbations, multi-scale log-integration, and residual clipping $T_s(\sigma)$ (matched scrambled-Sobol Gaussian MC probe budgets of $64$ draws/site on the $40$ paired KDE trials and $128$ draws/site on MultiScale and spike settings; $20$ trials per spike setting). The rightmost column reports the worst-case exact isomorphism rate across all three tested settings.}
\label{tab:app-mech}
\centering
\scriptsize
\setlength{\tabcolsep}{0pt}
\renewcommand{\arraystretch}{1.06}
\begin{tabular*}{\textwidth}{@{\extracolsep{\fill}}l cc ccc cc r@{}}
\toprule
 & \multicolumn{2}{c}{Paired KDE (5-Comp)} & \multicolumn{3}{c}{Low-Risk Multi-Scale ($L_{\log}{<}0.002$)} & \multicolumn{2}{c}{Severe Spikes} & \multicolumn{1}{c@{}}{Across 3} \\
\cmidrule(lr){2-3}\cmidrule(lr){4-6}\cmidrule(lr){7-8}
Probe Variant & Iso.$\uparrow$ & Bridges$\downarrow$ & Iso.$\uparrow$ & Supp.\ Rec.$\uparrow$ & Cand.\ Loss$\downarrow$ & Iso.$\uparrow$ & $d_H\downarrow$ & Min Iso.$\uparrow$ \\
\midrule
Zero-Cov.\ $\|\tilde u(x,s)\|$ (raw / clip.) & 0/40 & 40 & 20/20$^\ddagger$ & 100.0\% & -- & 0/20 & 0.570 & 0\% \\
Single-scale Gaussian ($\sigma = s$, raw) & 37/40 & \textbf{0} & 0/20 & 92.7\% & 114/115 & 4/20 & 0.360 & 0\% \\
Single-scale Gaussian ($\sigma = s$, clip.) & 37/40 & \textbf{0} & 0/20 & 92.7\% & 114/115 & 10/20 & 0.277 & 0\% \\
Single-scale Gaussian ($\sigma = \sqrt{sS}$, clip.) & \textbf{40/40} & \textbf{0} & 0/20 & 48.5\% & -- & \textbf{20/20} & \textbf{0.116} & 0\% \\
Multi-scale Gaussian ($[s, S]$, raw) & 39/40 & \textbf{0} & \textbf{20/20} & 99.7\% & 17/17 & 10/20 & 0.273 & 50\% \\
\textbf{Multi-scale Gaussian ($[s, S]$, clip., Ours)} & 39/40 & \textbf{0} & \textbf{20/20} & \textbf{99.8\%} & \textbf{0/17} & 13/20 & 0.245 & \textbf{65\%} \\
\bottomrule
\end{tabular*}\par
\vspace{2pt}
{\raggedright\scriptsize $^\ddagger$On MultiScale, pointwise score-norm accepts $100\%$ of independently tested corridor-midline sites (failing without coarse candidate pre-projection), whereas single-scale Gaussian probes at $\sigma = 0.18$ and $\sqrt{sS} = 0.514$ blur the half-gap $0.10$ corridor and $0.14$ loop ($0/20$ Iso.). Spike experiments use a common piecewise quadrature rule aligned with the prescribed perturbation bands at equal Gaussian query budgets across probe variants. Narrow-band exterior spikes ($L_{\log} = 9.1{\times}10^{-4}$) hit $115$ single-scale ($\sigma = s$) sites (losing $114/115$ raw and clipped) and $17$ multi-scale sites (losing $17/17$ raw vs.\ $0/17$ clipped; `--' indicates zero perturbed candidate hits). Severe near-graph spikes test heights $25, 100, 500$ ($L_{\log} \in [0.132, 302.9]$, $20$ trials per height), yielding identical recovery counts across all three heights.\par}
\end{table}

\begin{table}[ht]
\caption{Matched ($1{\times}Q$) and doubled ($2{\times}Q$) score-query budget comparison across all $18$ trained 2D--8D log-uniform DSM networks of Table~\ref{tab:neural-dsm}. All extraction methods evaluate identical trained score networks and share the same $0.83s$-thinned ball-cover or $1.1s$-thinned RNG graph extractor; reported queries include candidate proposals and tip refinement.}
\label{tab:app-budget}
\centering
\scriptsize
\setlength{\tabcolsep}{2pt}
\renewcommand{\arraystretch}{1.05}
\begin{tabular*}{\textwidth}{@{\extracolsep{\fill}}l r cccc ccc@{}}
\toprule
 & & \multicolumn{4}{c}{Per-Benchmark Iso.$\uparrow$} & \multicolumn{3}{c@{}}{Aggregate ($18$ Networks)} \\
\cmidrule(lr){3-6}\cmidrule(l){7-9}
Method & Queries & Urban & Vasc. & Arbor & Loops & Total Iso.$\uparrow$ & Deg.\ Acc.$\uparrow$ & $d_H\downarrow$ \\
\midrule
\textbf{Weak-Energy Cover (Ours)} & $64{,}891$ & \textbf{5/5} & \textbf{5/5} & \textbf{3/5} & \textbf{3/3} & \textbf{16/18} & \textbf{100.0\%} & \textbf{\pmval{0.102}{0.038}} \\
PF-Cover (orig.\ $2{,}048{\times}25$ NFE) & $51{,}313$ & 2/5 & 0/5 & 0/5 & 0/3 & 2/18 & 80.0\% & \pmval{0.153}{0.054} \\
PF-Cover ($1{\times}Q$, more samples) & $65{,}003$ & 2/5 & 0/5 & 0/5 & 0/3 & 2/18 & 79.3\% & \pmval{0.159}{0.056} \\
PF-Cover ($1{\times}Q$, more ODE steps) & $66{,}321$ & 2/5 & 1/5 & 0/5 & 0/3 & 3/18 & 78.7\% & \pmval{0.174}{0.084} \\
PF-Cover ($2{\times}Q$, doubled samples) & $129{,}909$ & 0/5 & 0/5 & 0/5 & 0/3 & 0/18 & 72.1\% & \pmval{0.205}{0.079} \\
PF-RNG ($1{\times}Q$ / $2{\times}Q$) & $64.9\text{k} / 129.8\text{k}$ & 0/5 & 0/5 & 0/5 & 0/3 & 0/18 & 77.5\% / 74.3\% & 0.545 / 0.695 \\
Zero-Cover ($1{\times}Q$ / $2{\times}Q$) & $65.1\text{k} / 130.1\text{k}$ & 0/5 & 0/5 & 0/5 & 0/3 & 0/18 & 12.5\% / 16.6\% & 1.627 / 1.330$^\dagger$ \\
\bottomrule
\end{tabular*}\par
\vspace{2pt}
{\raggedright\scriptsize Deg.\ Acc.: fraction of ground-truth canonical vertices spatially matched with exact incident degree (spurious interior breaks or cycles can alter $\hat\beta$ without changing true vertex degrees). Crossings of designated corridor-midline slabs across $18$ runs: $0$ for Weak-Energy, orig.\ PF-Cover, and $1{\times}Q$ sample-matched PF-Cover/PF-RNG; $2$ for $1{\times}Q$ step-matched PF-Cover; $11$ and $10$ for $2{\times}Q$ PF-Cover and PF-RNG; $173$ and $202$ for $1{\times}Q$ and $2{\times}Q$ Zero-Cover ($^\dagger$empty on all three 8D runs). At the doubled $2{\times}Q$ sampling budget, $16/18$ PF-Cover reconstructions contain excess cycles under the fixed spatial reduction rule ($8/18$ at $1{\times}Q$ sample-matched, $6/18$ at $1{\times}Q$ step-matched). On NeuralArbor-3D, the two non-isomorphic runs are seed $333$ ($\hat\beta=(2,2)$, extra component) and seed $555$ ($\hat\beta=(1,3)$, extra cycle).\par}
\end{table}

\begin{table}[ht]
\caption{Independent weak-energy probe separation across all $18$ trained 2D--8D neural score networks, bypassing candidate proposals and $0.85$ pre-screening at fixed cutoff $b_s + 1.1$.}
\label{tab:app-probes}
\centering
\scriptsize
\setlength{\tabcolsep}{3pt}
\renewcommand{\arraystretch}{1.06}
\begin{tabular*}{\textwidth}{@{\extracolsep{\fill}}l cc rr@{}}
\toprule
Benchmark (Networks) & Support Accepted & Off-Support Rejected & Min Gap ($\min A_{\mathrm{off}} - \max A_{\mathrm{on}}$) & Mean Gap \\
\midrule
UrbanGrid-2D ($5$) & $4{,}220/4{,}220$ ($100\%$) & $1{,}920/1{,}920$ ($100\%$) & $1.512$ & $1.688$ \\
VascularTree-2D ($5$) & $3{,}410/3{,}410$ ($100\%$) & $1{,}920/1{,}920$ ($100\%$) & $1.294$ & $1.499$ \\
NeuralArbor-3D ($5$) & $4{,}503/4{,}505$ ($99.96\%$) & $1{,}920/1{,}920$ ($100\%$) & $0.663$ & $1.227$ \\
EmbeddedLoops-8D ($3$) & $1{,}074/1{,}074$ ($100\%$) & $1{,}152/1{,}152$ ($100\%$) & $9.034$ & $9.538$ \\
\midrule
\textbf{Total ($18$ Networks)} & $\mathbf{13{,}207/13{,}209}$ ($\mathbf{99.98\%}$) & $\mathbf{6{,}912/6{,}912}$ ($\mathbf{100\%}$) & $\mathbf{18/18}$ \textbf{positive} & $2.816$ \\
\bottomrule
\end{tabular*}\par
\vspace{2pt}
{\raggedright\scriptsize Across all $18$ networks, single-network gaps range from $0.663$ to $9.823$ (mean $2.816$). Both non-isomorphic NeuralArbor-3D runs still exhibit clear positive weak-energy separation: seed $333$ achieves $100\%$ support acceptance (gap $1.265$) and seed $555$ achieves $99.89\%$ support acceptance (gap $0.663$).\par}
\end{table}

\begin{table}[ht]
\caption{Post-processing hyperparameter sensitivity across $25$ (thinning, link) settings ($\{0.50, 0.70, 0.83, 1.00, 1.20\}s \times \{2.0, 2.5, 3.0, 3.5, 4.0\}s$) on the same $18$ trained 2D--8D neural DSM networks. Under per-benchmark oracle selection, PF-Cover peaks at $5/18$ ($0/3$ in 8D across all $25$ settings).}
\label{tab:app-sens}
\centering
\footnotesize
\setlength{\tabcolsep}{2pt}
\renewcommand{\arraystretch}{1.05}
\begin{tabular*}{\textwidth}{@{\extracolsep{\fill}}l cc cc c cc@{}}
\toprule
Method & Default & $d_H\downarrow$ & Best Glob. & Best Cell & Oracle$^\star$ & Mean & Median \\
\midrule
\textbf{Weak-Energy Cover (Ours)} & \textbf{16/18} & \textbf{0.102} & \textbf{17/18} & $(0.83s, 3.5s)$ & \textbf{17/18} & \textbf{9.24/18} & \textbf{11.0/18} \\
PF-Cover ($1{\times}Q$, samples) & 2/18 & 0.159 & 3/18 & $(1.00s, 3.0s)$ & 5/18 & 0.80/18 & 0.0/18 \\
PF-Cover ($2{\times}Q$, doubled) & 0/18 & 0.205 & 3/18 & $(1.00s, 2.5s)$ & 5/18 & 0.40/18 & 0.0/18 \\
\bottomrule
\end{tabular*}\par
\vspace{2pt}
{\raggedright\scriptsize $^\star$Per-benchmark oracle upper bound selects the single best (thinning, link) pair separately for each of the four benchmarks using ground truth (diagnostic only): Weak-Energy Cover achieves $5/5, 5/5, 4/5, 3/3$; $1{\times}Q$ PF-Cover achieves $3/5, 1/5, 1/5, 0/3$; $2{\times}Q$ PF-Cover achieves $3/5, 2/5, 0/5, 0/3$.\par}
\end{table}

\begin{table}[ht]
\caption{Pre-screening and quadrature ablations of the practical neural decoder across all $18$ trained 2D--8D log-uniform DSM networks, comparing the $0.85$ pre-screening heuristic, weak-energy filtering and ranking, and deterministic vs.\ continuous randomized Monte Carlo quadrature (all variants share the same $0.83s$-thinned, $3s$-linked ball-cover extractor).}
\label{tab:app-decoder}
\centering
\scriptsize
\setlength{\tabcolsep}{0pt}
\renewcommand{\arraystretch}{1.05}
\begin{tabular*}{\textwidth}{@{\extracolsep{\fill}}l cccc ccc r@{}}
\toprule
 & \multicolumn{4}{c}{Per-Benchmark Iso.$\uparrow$} & \multicolumn{4}{c@{}}{Aggregate ($18$ Networks)} \\
\cmidrule(lr){2-5}\cmidrule(l){6-9}
Decoder Variant & Urban & Vasc. & Arbor & Loops & Total Iso.$\uparrow$ & $d_H\downarrow$ & Crossings$\downarrow$ & Mean Queries \\
\midrule
\textbf{Default ($0.85$ screen + Det.\ $8$-GL$\times$CP)} & \textbf{5/5} & \textbf{5/5} & 3/5 & \textbf{3/3} & 16/18 & \pmval{0.102}{0.038} & \textbf{0} & $64{,}891$ \\
Filtering only (weak-energy mask, density rank) & 4/5 & \textbf{5/5} & 2/5 & 2/3 & 13/18 & \pmval{0.108}{0.040} & \textbf{0} & $64{,}895$ \\
Ranking only (no mask, weak-energy rank) & 4/5 & 3/5 & 3/5 & \textbf{3/3} & 13/18 & \pmval{0.323}{0.658} & 2 & $64{,}899$ \\
\texttt{Screen-only} ($0.85$ screen, no weak energy) & 4/5 & 3/5 & 2/5 & 2/3 & 11/18 & \pmval{0.326}{0.657} & 1 & $32{,}848$ \\
Relaxed screen ($\|\tilde u\|\le 1.50$ + Det.) & \textbf{5/5} & 4/5 & 2/5 & 0/3 & 11/18 & \pmval{0.116}{0.061} & \textbf{0} & $70{,}014$ \\
No threshold ($\infty$, w/\ $0.65s$ step + Det.) & 1/5 & 0/5 & 0/5 & 0/3 & 1/18 & \pmval{0.181}{0.044} & \textbf{0} & $106{,}798$ \\
No threshold \& no $0.65s$ step + Det. & 0/5 & 0/5 & 0/5 & 0/3 & 0/18 & \pmval{0.176}{0.057} & \textbf{0} & $111{,}605$ \\
\midrule
$0.85$ screen + Strat.\ Rand.\ MC ($128$/site) & 2/5 & \textbf{5/5} & 3/5 & \textbf{3/3} & 13/18 & \pmval{0.105}{0.047} & \textbf{0} & $122{,}660$ \\
\textbf{$0.85$ screen + Strat.\ Rand.\ MC ($256$/site)} & \textbf{5/5} & \textbf{5/5} & \textbf{4/5} & \textbf{3/3} & \textbf{17/18} & \pmval{0.102}{0.045} & \textbf{0} & $212{,}476$ \\
No threshold (w/\ $0.65s$ step) + Strat.\ MC ($256$) & 2/5 & 0/5 & 0/5 & 0/3 & 2/18 & \pmval{0.187}{0.061} & \textbf{0} & $457{,}844$ \\
$0.85$ screen + App.~\ref{app:energy} i.i.d.\ MC ($512$/site) & \textbf{5/5} & \textbf{5/5} & 2/5 & \textbf{3/3} & 15/18 & \textbf{\pmval{0.101}{0.043}} & \textbf{0} & $392{,}120$ \\
\bottomrule
\end{tabular*}\par
\vspace{2pt}
{\raggedright\scriptsize CP: cross-polytope. Continuous stratified randomized MC draws independent uniform log-scales inside $8$ equal strata and i.i.d.\ $Z \sim \mathcal{N}(0, I_D)$ at each site; App.~\ref{app:energy} i.i.d.\ MC uses exact importance sampling $\sigma_i \sim T_s\,\dd\log\sigma / W$. Across the $18$ networks, default weak-energy filtering rejects $72/12{,}631$ ($0.57\%$) pre-screened candidates while also replacing local-density landmark thinning priority with weak-energy priority; isolating both factors shows each raises exact recovery from $11/18$ to $13/18$, with filtering removing the severe Hausdorff outliers and crossings ($d_H = 0.108$ vs.\ $0.323$ for ranking only, $0$ vs.\ $2$ crossings) and ranking improving 3D/8D recovery ($3/5$ and $3/3$ vs.\ $2/5$ and $2/3$). \texttt{Screen-only}'s mean $d_H = 0.326$ is driven by two severe outliers ($1.340, 2.687$) relative to median $0.105$ (Default median $0.089$). Removing the $0.85$ threshold preserves zero corridor-midline crossings ($0/18$) and tubular localization ($d_H \approx 0.18$), but yields excess cycles in $17/18$ runs under the fixed-radius ball-cover extractor.\par}
\end{table}

\begin{figure}[ht]
  \centering
  \includegraphics[width=0.52\textwidth]{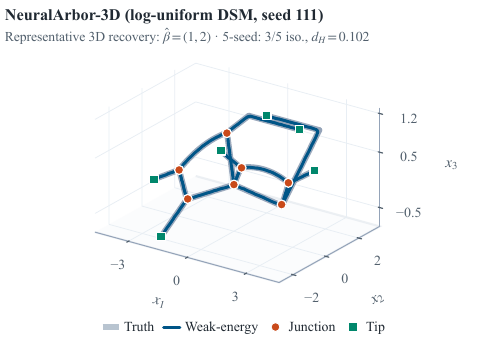}
  \caption{\textbf{Representative 3D neural reconstruction.} Weak-Energy Cover from a trained log-uniform DSM network on NeuralArbor-3D (seed $111$; see Table~\ref{tab:neural-dsm} for aggregate five-seed performance).}
  \label{fig:arbor3d}
\end{figure}

\begin{figure}[ht]
  \centering
  \includegraphics[width=0.62\textwidth]{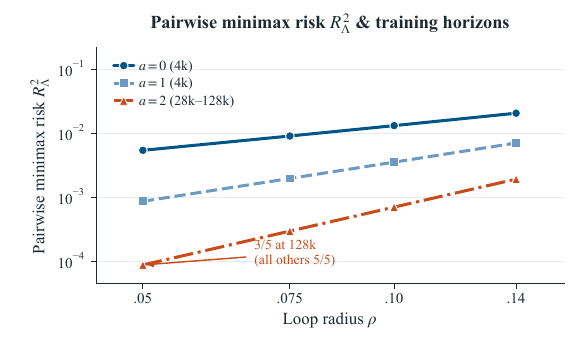}
  \caption{Exact pairwise minimax risk $R_\Lambda^2$ and full-horizon training budgets on PendantLoop-2D$(\rho)$ across all $12$ scale--exponent conditions ($\rho \in \{0.05, 0.075, 0.10, 0.14\}$, $a \in \{0, 1, 2\}$, five paired seeds per cell; see Figure~\ref{fig:pendant} for matched-budget trajectories).}
  \label{fig:app-pendant}
\end{figure}

\begin{table}[ht]
\caption{Controlled neural recovery on PendantLoop-2D$(\rho)$ across $12$ scale--exponent conditions ($60$ networks, five seeds per cell). Exponents $a = 0$ and $a = 1$ share an identical $4{,}000$-step training budget and checkpoint schedule; $a = 2$ uses longer full-horizon budgets ($28\text{k}$--$128\text{k}$ steps) to resolve fine loops (`--': checkpoint not on the $a=2$ schedule). Columns report exact pairwise minimax risk $R_\Lambda^2$, intermediate matched-step exact isomorphism counts, final recovery, and final mean excess risks $L_a, L_{\log}$.}
\label{tab:app-pendant}
\centering
\footnotesize
\setlength{\tabcolsep}{2.8pt}
\renewcommand{\arraystretch}{1.05}
\begin{tabular*}{\textwidth}{@{\extracolsep{\fill}}cc rr ccc c rr@{}}
\toprule
 & & & & \multicolumn{3}{c}{Matched-Step Iso.\ ($/5$)} & Final & \multicolumn{2}{c@{}}{Final Mean Risk} \\
\cmidrule(lr){5-7}\cmidrule(l){9-10}
$a$ & $\rho$ & $R_\Lambda^2$ & Budget & $850$ & $1{,}200$ & $1{,}800$ & Iso.\ ($/5$) & $L_a$ & $L_{\log}$ \\
\midrule
$0$ & $0.050$ & $5.46{\times}10^{-3}$ & $4\text{k}$ & $2$ & $5$ & $5$ & $5/5$ & $1.44{\times}10^{-3}$ & $1.44{\times}10^{-3}$ \\
$0$ & $0.075$ & $9.14{\times}10^{-3}$ & $4\text{k}$ & $4$ & $5$ & $5$ & $5/5$ & $1.46{\times}10^{-3}$ & $1.46{\times}10^{-3}$ \\
$0$ & $0.100$ & $1.33{\times}10^{-2}$ & $4\text{k}$ & $3$ & $5$ & $5$ & $5/5$ & $1.43{\times}10^{-3}$ & $1.43{\times}10^{-3}$ \\
$0$ & $0.140$ & $2.08{\times}10^{-2}$ & $4\text{k}$ & $5$ & $5$ & $5$ & $5/5$ & $1.39{\times}10^{-3}$ & $1.39{\times}10^{-3}$ \\
\midrule
$1$ & $0.050$ & $8.74{\times}10^{-4}$ & $4\text{k}$ & $0$ & $0$ & $0$ & $5/5$ & $1.16{\times}10^{-3}$ & $4.60{\times}10^{-3}$ \\
$1$ & $0.075$ & $1.99{\times}10^{-3}$ & $4\text{k}$ & $0$ & $0$ & $0$ & $5/5$ & $1.27{\times}10^{-3}$ & $4.27{\times}10^{-3}$ \\
$1$ & $0.100$ & $3.57{\times}10^{-3}$ & $4\text{k}$ & $0$ & $0$ & $1$ & $5/5$ & $1.20{\times}10^{-3}$ & $3.28{\times}10^{-3}$ \\
$1$ & $0.140$ & $7.12{\times}10^{-3}$ & $4\text{k}$ & $0$ & $1$ & $5$ & $5/5$ & $1.14{\times}10^{-3}$ & $2.49{\times}10^{-3}$ \\
\midrule
$2$ & $0.050$ & $8.85{\times}10^{-5}$ & $128\text{k}$ & -- & -- & -- & $3/5$ & $1.44{\times}10^{-4}$ & $4.44{\times}10^{-3}$ \\
$2$ & $0.075$ & $2.99{\times}10^{-4}$ & $56\text{k}$ & -- & -- & -- & $5/5$ & $1.74{\times}10^{-4}$ & $3.47{\times}10^{-3}$ \\
$2$ & $0.100$ & $7.09{\times}10^{-4}$ & $32\text{k}$ & -- & -- & -- & $5/5$ & $2.46{\times}10^{-4}$ & $3.16{\times}10^{-3}$ \\
$2$ & $0.140$ & $1.94{\times}10^{-3}$ & $28\text{k}$ & -- & -- & -- & $5/5$ & $2.74{\times}10^{-4}$ & $2.27{\times}10^{-3}$ \\
\bottomrule
\end{tabular*}\par
\vspace{2pt}
{\raggedright\scriptsize Because $R_\Lambda^2(G, H)$ characterizes worst-case recovery over all score oracles (Proposition~\ref{prop:operational}), an individual SGD-trained network whose error is not concentrated adversarially on the loop can still recover $G$ when $L_a(u_\theta) > R_\Lambda^2(G, H)$ (as at $\rho = 0.05$, $a \in \{1, 2\}$).\par}
\end{table}

\end{document}